\documentclass[manuscript]{acmart}
\AtBeginDocument{%
  }

\usepackage{microtype}
\usepackage{graphicx}
\usepackage{subcaption}
\usepackage{booktabs} 
\usepackage{mathrsfs} 

\usepackage{hyperref}

\usepackage{amsmath}
\usepackage{mathtools}
\usepackage{amsthm}

\usepackage[capitalize,noabbrev]{cleveref}

\theoremstyle{plain}
\newtheorem{theorem}{Theorem}[section]
\newtheorem{proposition}[theorem]{Proposition}
\newtheorem{lemma}[theorem]{Lemma}
\newtheorem{corollary}[theorem]{Corollary}
\theoremstyle{definition}
\newtheorem{definition}[theorem]{Definition}

\theoremstyle{remark}
\newtheorem{remark}[theorem]{Remark}
\newtheorem{example}[theorem]{Example}

\acmJournal{JACM}

\setcopyright{none}
\acmDOI{}
\acmISBN{}
\begin{document}

\title{Relative Weight Allocation: A New Paradigm for Expressivity Analysis}

\author{Ye Su}
\affiliation{%
  \institution{Shenzhen Institutes of Advanced Technology, Chinese Academy of Sciences}
  \city{Shenzhen}
  \country{China}
}
\affiliation{%
  \institution{University of Chinese Academy of Sciences}
  \city{Beijing}
  \country{China}
}

\author{Chunwei Ma}
\affiliation{%
  \institution{JMP Statistical Discovery}
  \city{Cary}
  \state{NC}
  \country{USA}
}

\author{Deyu Zhou}
\affiliation{%
  \institution{Southeast University}
  \city{Nanjing}
  \country{China}
}

\author{Yong Liu}
\correspondingauthor
\affiliation{%
  \institution{Gaoling School of Artificial Intelligence, Renmin University of China}
  \city{Beijing}
  \country{China}
}
\email{liuyonggsai@ruc.edu.cn}

\renewcommand{\shortauthors}{Su et al.}
\begin{abstract}
We propose \textbf{expressivity through relative weight allocation}, a new paradigm that extends expressivity analysis beyond universal approximation and linear-region counting to the geometry of decision regions induced by pairwise weight comparisons. To our knowledge, this is the first geometric measure of expressivity by the maximum number of connected input regions an architecture can realize under fixed comparisons that distinguish both weight orderings and ranges of pairwise weight ratios. To count these regions, we introduce \textbf{log-ratio region counting}, a new geometric tool for any normalized exponential model at finite temperature. This tool converts weight comparisons exactly into thresholds on score differences, revealing partitions that the two earlier paradigms for expressivity analysis do not directly characterize. We apply our paradigm to three classes of normalized exponential models and establish tight expressivity bounds for each. Our log-ratio partition reveals where the ratio of the two largest weights crosses a decision threshold while the complete ordering remains fixed. We observe such crossings between neighboring patches in all 34 COCO images and between successive prefixes in \(1{,}625\) of the \(2{,}210\) test sentences from the Stanford Sentiment Treebank. This study links what models can represent to how relative weights shape decisions, informing model selection and design for specific tasks.
\end{abstract}

\ccsdesc[500]{Theory of computation~Machine learning theory}
\ccsdesc[300]{Computing methodologies~Neural networks}
\ccsdesc[300]{Theory of computation~Computational geometry}
\ccsdesc[300]{Mathematics of computing~Combinatorics}

\keywords{Log-ratio regions, geometric topology, normalized exponential models, expressivity, softmax attention}


\maketitle

\section{Introduction}
\label{sec:introduction}

The rapid development of large language models has made it increasingly important to understand how architectural choices shape their expressive power \citep{zhao2023survey,minaee2024large,strobl2024formal}. An architecture's \emph{expressivity} refers to the variety and complexity of the input--output relationships it can represent as its parameters vary. In language modeling, one such relationship is the mapping from a given context to a probability distribution over possible next tokens. In a Transformer, the same context also determines how much weight each attention head assigns to different positions when combining information to make that prediction \citep{vaswani2017attention}. Both the next-token probabilities and the attention weights are computed using softmax, which divides each score by a temperature \(\tau>0\), exponentiates the scaled scores, and normalizes the results to sum to one. For two fixed, unequal scores, lowering \(\tau\) increases the ratio of the larger weight to the smaller one. The same normalization governs soft expert allocation in mixtures of experts and posterior probabilities in Gaussian mixture models \citep{jacobs1991adaptive,bishop2006pattern}. A common question across these models is how flexibly a given architecture can redistribute these weights as the input varies.

\begin{figure*}[t]
    \centering
    {\includegraphics[width=\linewidth]{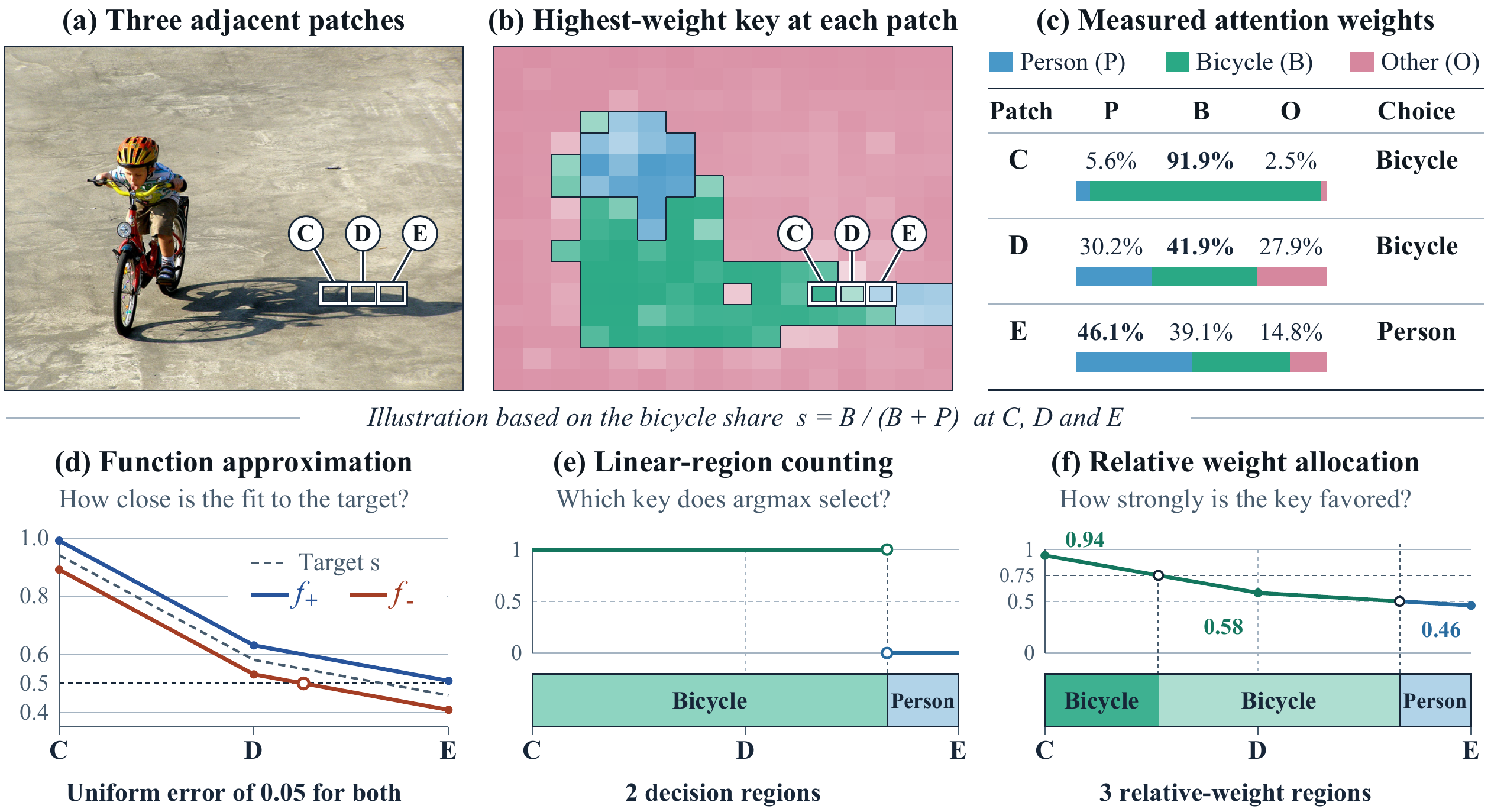}}
    \caption{\textbf{Approximation error, zero-temperature routing, and relative weight allocation.}
    (a)--(c) Attention weights at three adjacent patches. In (b), color identifies the highest-weight key and darker shades indicate larger weights. The choice in (c) compares the bicycle and person weights.
    In (d)--(f), \(s\) is obtained by linearly interpolating the measured shares \(B/(B+P)\) at the equally spaced positions C, D, and E. (d) The two approximations \(f_\pm=s\pm0.05\) have the same uniform error, but only \(f_-\) reproduces the switch from bicycle to person.
    (e) Applying the argmax rule to the two shares \(s\) and \(1-s\) yields a bicycle indicator equal to \(1\) where \(s>1/2\) and \(0\) where \(s<1/2\). The tie separates two constant regions.
    (f) The illustrative reference level \(\eta=0.75\) corresponds to a bicycle-to-person weight ratio \(B/P=3\). The two green intervals distinguish \(s>\eta\) from \(1/2<s<\eta\). Both favor the bicycle. The blue interval, where \(s<1/2\), favors the person. Only the crossing at \(1/2\) changes which of the two keys receives more weight.}
    \label{fig:intro-weight-crossings}
\end{figure*}

This flexibility matters because changes in the relative magnitudes of the weights can affect predictions and downstream decisions even when their ordering remains unchanged. Consider three adjacent patches along the bicycle's shadow in Fig.~\ref{fig:intro-weight-crossings}~(a)--(c). An attention head uses each patch feature as a query and assigns weights \(P\), \(B\), and \(O\) to three fixed keys representing Person, Bicycle, and Other, respectively. In Fig.~\ref{fig:intro-weight-crossings}~(c), we choose the bicycle if \(B>P\) and the person if \(P>B\). At C, the bicycle has a large lead. At D, the gap narrows, but the bicycle still leads. At E, the person receives more weight. The choice of the winning key thus treats C and D alike, although a decision rule that also accounts for the size of the lead could distinguish them. For any fixed decision rule, each weight map an architecture can realize induces a mapping from inputs to decisions. The variety and complexity of these mappings therefore reflect one aspect of the architecture's expressivity. \textbf{\emph{Can the prevailing paradigms for analyzing expressivity capture an architecture's ability to represent both the narrowing of a lead and its eventual reversal?}}

The first paradigm, \emph{function approximation}, asks how accurately a model can reproduce a target function \citep{cybenko1989approximation}. Within this paradigm, universal approximation results establish that a model family can approximate every function in a specified class to arbitrary accuracy as its size grows \citep{hornik1991approximation,yun2020transformers}. In our example, the decision depends on whether the bicycle's share \(B/(B+P)\) lies above or below \(1/2\). In Fig.~\ref{fig:intro-weight-crossings} (d), we linearly interpolate the measured shares at C, D, and E to obtain a target function \(s\). The two approximations \(f_\pm=s\pm0.05\) have the same uniform error, defined here as the maximum absolute deviation from \(s\) between C and E. Both favor the bicycle at C and D, but only \(f_-\) favors the person at E. Thus, the approximation error alone does not determine whether the model reproduces the switch from bicycle to person.

The second paradigm, \emph{linear-region counting}, measures the maximum number of linear regions an architecture can realize \citep{pascanu2013number,montufar2014number,serra2018bounding}. A linear region is a maximal connected open set on which the model computes a fixed affine function \citep{xiong2020number,xiong2024number}. Even with affine scores, a nonconstant softmax weight map at finite positive temperature cannot agree with an affine function on any nonempty open set \citep{gao2017properties,su2026geometric}. To count linear regions in conditioned Transformers, Su and Liu~\cite{su2026geometric} use tropical geometry to analyze the zero-temperature limit. In our example, conditioning means holding the keys fixed as the query varies. Away from ties, softmax converges as \(\tau\to0^+\) to an \(\arg\max\) rule that assigns all the weight to the highest-scoring key. In Fig.~\ref{fig:intro-weight-crossings} (e), this rule yields two regions on which the selector is constant and hence affine. Labeling these regions by the winning key recovers the bicycle-or-person decision at every input away from the tie. Even this labeled partition, however, cannot determine how the weights vary within each region. For instance, multiplying all scores by a constant \(a>0\) preserves the complete weight ordering and all \(\arg\max\) decision boundaries. At a fixed positive temperature, this scaling maps the bicycle-to-person attention weight ratio \(B/P\) to \((B/P)^a\). This example shows directly that the same decision partition can correspond to different patterns of weight variation across the input domain.

The two approximations in Fig.~\ref{fig:intro-weight-crossings}~(d) have the same uniform error but disagree on whether the person takes the lead at E. The zero-temperature partition in panel~(e) locates the switch from bicycle to person but places C and D in the same region. Yet the interpolated bicycle share \(s\) in panel~(f) decreases more from C to D than from D to E. Suppose a downstream rule selects the bicycle if and only if \(s\) exceeds a fixed reference level \(\eta\), with \(s(D)<\eta<s(C)\). This rule changes its decision between C and D, even though \(s\) follows a single affine rule throughout that interval and the bicycle still leads. The winner changes only between D and E, when \(s\) crosses \(1/2\). Reproducing both transitions requires at least three connected regions under the two comparisons, whereas the winner alone distinguishes only two. Neither approximation error nor the number of linear regions directly measures how finely an architecture can partition the input space under fixed weight comparisons. This gap calls for a new paradigm for analyzing expressivity grounded in the geometry of the decision regions induced by these comparisons. \textbf{\emph{At finite temperature, how can we quantify an architecture's capacity to vary both the ordering and the relative magnitudes of its normalized weights across inputs?}}

\subsection{Our Contributions}
\label{sec:introduction-contributions}

To answer this question, we propose a new paradigm called \textbf{expressivity through relative weight allocation}. It captures changes in both the ordering and the relative magnitudes of normalized weights across inputs. Under this paradigm, we first specify which changes in relative weight allocation should distinguish inputs and then measure how finely an architecture can partition the input space according to these distinctions.

\begin{definition}[Expressivity through relative weight allocation]
\label{def:express_paradigm}
Let \(d\geq1\) and \(N\geq2\) be integers. Let \(D\subseteq\mathbb R^d\) be a nonempty connected open input domain and let
\(\mathcal F=\{w_\theta:\theta\in\Theta\}\) be a family of continuous weight maps with nonempty admissible parameter set \(\Theta\). For each \(\theta\in\Theta\) and \(x\in D\), the weights \(w_{\theta,j}(x)\), \(1\leq j\leq N\), are positive and satisfy \(\sum_{j=1}^N w_{\theta,j}(x)=1\).
Fix a finite set of comparison factors \(\Gamma\subset(0,\infty)\) containing \(1\). For \(1\leq j<k\leq N\) and \(\gamma\in\Gamma\), we compare \(w_{\theta,j}(x)\) with \(\gamma w_{\theta,k}(x)\). The factor \(1\) records the ordering of the pair. The other factors distinguish ranges of the ratio \(w_{\theta,j}(x)/w_{\theta,k}(x)\).
For fixed \(\theta\), let \(E_{\theta,jk}(\gamma):=\{x\in D:w_{\theta,j}(x)=\gamma w_{\theta,k}(x)\}\) denote the set of inputs at which this ratio equals \(\gamma\).
We omit equalities that hold throughout \(D\) because they distinguish no inputs. Let \(\mathcal S_\theta(\Gamma):=\bigcup_{j<k,\,\gamma\in\Gamma,\,E_{\theta,jk}(\gamma)\neq D}E_{\theta,jk}(\gamma)\) denote the union of the remaining equality sets.
Each connected component of \(D\setminus\mathcal S_\theta(\Gamma)\) is a \emph{relative-weight region}. By continuity, all comparison outcomes are constant within each region, although distinct regions may have identical outcomes.
Let \(b_0(X)\) denote the number of connected components of a set \(X\). For fixed \(D\) and \(\Gamma\), we define the expressivity of \(\mathcal F\) as the supremum of the region count over \(\theta\in\Theta\). When finite, this supremum equals the \emph{maximum number of relative-weight regions}.
\[
\boxed{
\mathcal C^{\mathrm{rel}}_\Gamma(\mathcal F;D)
:=\sup_{\theta\in\Theta}
b_0\!\left(D\setminus\mathcal S_\theta(\Gamma)\right).
}
\]
\end{definition}

This paradigm applies to models whose positive, normalized weights vary continuously with the input. In particular, it covers any normalized exponential model with continuous scores. To our knowledge, this is the first geometric measure of expressivity to distinguish both weight ordering and multiple levels of relative preference strength through connected input regions at finite temperature.

To analyze expressivity under this paradigm, we introduce \textbf{log-ratio region counting}, a new geometric counting tool that transforms relative-weight comparisons into a hyperplane arrangement in log-ratio coordinates. These coordinates uniquely determine the normalized weights.

\begin{definition}[Log-ratio region counting]
Fix \(\theta\in\Theta\) and let \(\Lambda:=\{\log\gamma:\gamma\in\Gamma\}\). Taking the last weight as a reference, define the log-ratio map \(\Phi_\theta:D\to\mathbb R^{N-1}\) by \(\Phi_\theta(x):=(\log(w_{\theta,j}(x)/w_{\theta,N}(x)))_{j=1}^{N-1}\). For \(y=(y_1,\ldots,y_{N-1})\in\mathbb R^{N-1}\), set \(y_N:=0\). For \(y=\Phi_\theta(x)\), we have \(y_j-y_k=\log(w_{\theta,j}(x)/w_{\theta,k}(x))\). Thus each comparison with factor \(\gamma\in\Gamma\) corresponds to the hyperplane \(y_j-y_k=c\), where \(c=\log\gamma\) and \(1\leq j<k\leq N\). Its inverse image under \(\Phi_\theta\) is \(H_{\theta,jk}(c):=E_{\theta,jk}(e^c)\). Retain only the hyperplanes that do not contain \(\Phi_\theta(D)\). Let \(\mathscr Q_{\theta,\Lambda}\) denote the chambers, namely the connected components of the complement of their union in \(\mathbb R^{N-1}\). For this fixed \(\theta\), the number of log-ratio regions is
\[
\boxed{R_{\theta,\Lambda}:=b_0\!\left(D\setminus\mathcal S_\theta(\Gamma)\right)=\sum_{Q\in\mathscr Q_{\theta,\Lambda}}b_0\!\left(\Phi_\theta^{-1}(Q)\right).}
\]
Each chamber \(Q\) specifies a combination of comparison outcomes. Every connected component of its inverse image contributes one input region, as proved in Proposition~\ref{prop:geometric-counting}.
\end{definition}

Taking the supremum over \(\theta\in\Theta\) gives \(\sup_{\theta\in\Theta}R_{\theta,\Lambda}=\mathcal C^{\mathrm{rel}}_\Gamma(\mathcal F;D)\). For normalized exponential weights with scores \(s_{\theta,j}(x)\) and temperature \(\tau>0\), the shared normalizer cancels exactly, giving $\log\frac{w_{\theta,j}(x)}{w_{\theta,k}(x)}
=\frac{s_{\theta,j}(x)-s_{\theta,k}(x)}{\tau}$. The resulting hyperplanes partition the space of reference score differences divided by \(\tau\) into chambers. The connected components of their inverse images are the input regions. This provides a common geometric counting method for different model architectures and makes changes in relative weight allocation accessible to rigorous expressivity analysis. Our main contributions are as follows.

\begin{itemize}
    \item \textbf{A geometric theory of relative weight allocation.}
    We propose a new paradigm for analyzing expressivity through relative weight allocation and introduce \emph{log-ratio region counting} as a novel geometric tool for quantifying it. We derive a geometric upper bound on the number of log-ratio regions by controlling how many chambers the log-ratio map reaches and how many connected components each inverse image has. For polynomial score differences on an input box, we establish a complementary algebraic bound directly in the input space.

    \item \textbf{Applications to multiple normalized exponential models.}
    We apply our geometric counting method to the three normalized exponential models studied in Section~\ref{sec:applications} and establish matching upper and lower bounds on the maximum number of log-ratio regions for each model. For \(2M+1\) equally spaced log-ratio levels \(\Lambda_{\delta,M}:=\{\nu\delta:\nu=-M,\ldots,M\}\) centered at zero, where \(\delta>0\) is the spacing and \(M\geq0\) is an integer, the tight bounds are
    \[
    \renewcommand{\arraystretch}{1.35}
    \begin{array}{@{}l@{\qquad}c@{}}
    \hline
    \text{\textbf{Model}} & \text{\textbf{Tight expressivity bound}} \\
    \hline
    \text{Single-layer, single-head softmax attention}
    & \Theta_r\!\left((M+1)^rN^{2r}\right) \\
    \text{Dense softmax gating in mixtures of experts}
    & \Theta_{r_{\mathrm g}}\!\left((M+1)^{r_{\mathrm g}}E^{2r_{\mathrm g}}\right) \\
    \text{Gaussian posterior weights}
    & \Theta_d\!\left((M+1)^{r_{\mathrm G}}n^{2r_{\mathrm G}}\right) \\
    \hline
    \end{array}
    \]
    Here \(N\), \(E\), and \(n\) denote the numbers of fixed keys, experts, and Gaussian components, respectively. For attention and expert gating, \(D\) is convex and the scores are affine, with no bound on coefficient magnitudes. For scores \(s_j(x)=a_j^\top x+b_j\) with \(a_j\in\mathbb R^d\) and \(b_j\in\mathbb R\), we consider the rank of the matrix with rows \((a_j-a_k)^\top\) for \(j<k\). We bound this rank by \(r\) for attention and \(r_{\mathrm g}\) for gating, where \(1\leq r\leq\min\{d,N-1\}\) and \(1\leq r_{\mathrm g}\leq\min\{d,E-1\}\).
    Attention uses one affine query and freely parameterized keys that remain fixed as the input varies. A query and key dimension \(d_k\geq r+1\) suffices to realize every attention weight map in this family.
    For Gaussian posterior weights, \(D=(-1,1)^d\) and \(r_{\mathrm G}:=\min\{d,n-1\}\). Each subscript on \(\Theta\) indicates the fixed parameter on which the implicit constants depend.

    \item \textbf{Interpretability and implications for model design.}
    We conduct experiments on COCO images and sentences from the Stanford Sentiment Treebank (SST) to evaluate the interpretability of our paradigm. We observe substantial changes in attention weights between neighboring image patches and in class probabilities between successive sentence prefixes, even when the complete ordering remains unchanged. Our log-ratio partition reveals where a prescribed weight comparison changes its outcome within a region of fixed ordering. These findings provide a basis for assessing whether a simplified architecture that retains only the \(\arg\max\) or the complete weight ordering can preserve the required decision behavior. In particular, our paradigm helps identify when retaining relative weight information is essential for reproducing decisions that depend on whether one weight exceeds a specified multiple of another.
\end{itemize}

\subsection{Discussion}
\label{sec:introduction-discussion}

\textit{\textbf{Our study extends expressivity analysis beyond the existing results on function approximation and linear-region counting by characterizing an architecture's capacity to redistribute weights across the input domain.}} Universal approximation results establish conditions under which a model family can approximate every function in a specified class to arbitrary accuracy \citep{cybenko1989approximation,hornik1991approximation}. However, arbitrarily close outputs can induce different decisions under the same weight comparison. At the point where \(s=1/2\) in Fig.~\ref{fig:intro-weight-crossings}, the approximations \(s+\varepsilon\) and \(s-\varepsilon\) favor different keys for every sufficiently small \(\varepsilon>0\), although both have uniform error \(\varepsilon\). Linear-region counting characterizes the complexity of piecewise-linear computation through changes in affine representations \citep{pascanu2013number,montufar2014number}. Yet even when the scores remain affine throughout the input domain, their normalized weights can induce numerous distinct decision regions. These distinctions are essential because the ability to realize a required decision pattern can depend on the ratio of two weights, even when the complete weight ordering remains unchanged. Our new paradigm, \textbf{expressivity through relative weight allocation}, captures this previously unquantified aspect of expressivity by taking the supremum of the number of connected input regions over all admissible parameter values for fixed weight comparisons. To make this paradigm concrete, we introduce \textbf{log-ratio region counting}, a new geometric tool that converts these comparisons into level sets of score differences and enables exact region counting while preserving finite-temperature normalization.

The tight bounds quantify how much of this variation a model can realize. For the attention family with affine scores in Corollary~\ref{cor:single-head-tight}, the zero log-ratio level alone partitions inputs by weight ordering. At fixed score-difference rank bound \(r\), the ratio of the maximal region count for the \(2M+1\) equally spaced log-ratio levels in \(\Lambda_{\delta,M}\) to the maximum with the zero level alone is \(\Theta_r((M+1)^r)\). The lower-bound construction achieves this growth even though all pairwise comparisons must arise from a single set of scores. For fixed \(r\), the asymptotic order of the maximum is independent of the input dimension \(d\geq r\). For a fixed head, moving in a direction that leaves all score differences unchanged preserves every weight ratio.

For any finite collection of real-valued scores, the shared normalizer cancels in each ratio of normalized exponential weights. The geometric counting argument applies whenever the resulting weight map is continuous. The attention heads and expert gates studied here realize the same families of affine score differences, so their maximal region counts coincide for the same number of weights, rank bound, input domain, and comparison levels. Gaussian posteriors further show that changes in boundary geometry can leave the asymptotic growth of expressivity unchanged. Unequal covariances can produce curved boundaries and disconnected sets of inputs with identical comparison outcomes, yet a shared covariance already achieves the optimal growth order at fixed input dimension (Theorem~\ref{thm:gaussian-posterior-tight}). These applications illustrate how one geometric method can separate common counting structure from model-specific realization conditions.

Our experiments demonstrate the spatial interpretability of our paradigm in images and extend the analysis to successive prefixes of a sentence. In both settings, the log-ratio partition identifies where changes in relative weights alter the outcome of a prescribed decision rule. \textbf{\textit{A key insight is that a decision can change repeatedly within a single connected region of fixed weight ordering. No function of the ordering alone can reproduce these changes.}} In images, the ratio of the two largest attention weights can cross a decision threshold between neighboring patches even as all keys retain their ranks. In text, we observe three consecutive prefixes with the same class ordering. The ratio of the two largest class probabilities falls below the threshold for assigning a positive label and then rises above it again. The log-ratio partition locates both transitions. This observation yields a criterion for model simplification. The complete weight ordering suffices to reproduce a decision rule on a given input domain if and only if any two inputs with the same ordering yield the same decision, even when they lie in different connected regions.

\subsection{Further Related Work}
\label{sec:introduction-related-work}

A central question in the first paradigm, \emph{function approximation}, is whether a model family can approximate every function in a specified class arbitrarily well as its size grows. This property is known as \emph{universal approximation}. Classical results identify activation functions that make a single sufficiently wide hidden layer universal \citep{cybenko1989approximation,hornik1991approximation}. Later work studies how narrow a network can be when depth is allowed to grow \citep{kidger2020universal,park2021minimum}. For Transformers, universal approximation results cover dense attention with positional encodings and suitable sparse attention patterns \citep{yun2020transformers,yun2020sparse}. Other constructions use one self-attention layer with two feedforward networks \citep{kajitsuka2024universal} or two self-attention layers with linear transformations \citep{hu2025universal}. In mixtures of experts, softmax and Gaussian gates allow weighted combinations of expert outputs to approximate continuous regression functions on compact domains \citep{nguyen2016universal}. Some approximation proofs explicitly partition the input space. For instance, \citet{liu2025attention} use max-affine partitions to construct a single attention head with auxiliary linear transformations that approximates a target function. Even a small uniform approximation error leaves open how often one weight crosses a prescribed multiple of another.

The second paradigm measures geometric expressivity through the \emph{maximum number of linear regions} a fixed architecture can realize. Early constructions show that this maximum can grow exponentially with depth at a suitable fixed width \citep{pascanu2013number,montufar2014number}. \citet{serra2018bounding} sharpen the bounds for networks with rectified linear unit (ReLU) activations and develop methods for enumerating activation patterns. Related work examines region counts at random initialization \citep{hanin2019complexity} and the computational complexity of exact counting under different definitions of a region \citep{stargalla2025computational}. Geometric methods connect ReLU regions to polytope vertices \citep{zhang2018tropical} and yield sharp bounds for single-layer maxout networks \citep{montufar2022sharp}. Region-counting results also cover convolutional networks \citep{xiong2020number,xiong2024number}, general continuous piecewise-linear activations \citep{goujon2024number}, and piecewise-linear Kolmogorov--Arnold networks \citep{su2026tight}. For conditioned Transformers and sparse mixtures of experts, tropical methods characterize regions with a fixed winning key or a fixed set of selected experts \citep{su2026geometric,su2026sparsity}. In attention, a routing region is a connected component of the set of inputs with the same winning key. With nonlinear scores at finite temperature, the set of inputs within a routing region where the winner receives more than twice the weight of another fixed key can have several connected components. The routing count alone does not determine how many such components there are.

\subsection{Organization}
\label{sec:introduction-organization}

Section~\ref{sec:preliminaries} introduces normalized exponential models and reviews the mathematical background. Section~\ref{sec:log-ratio-counting} develops our new paradigm for analyzing expressivity through relative weight allocation, introduces log-ratio region counting as a new geometric tool, and establishes geometric and algebraic upper bounds on the number of log-ratio regions. Section~\ref{sec:applications} applies these counting principles to derive tight expressivity bounds for single-layer, single-head softmax attention, dense softmax gating in mixtures of experts, and Gaussian posterior weights. Section~\ref{sec:experiments} evaluates the interpretability of our paradigm by examining how attention weights vary across neighboring patches in COCO images and how class probabilities vary across successive prefixes of sentences from the Stanford Sentiment Treebank, even when the respective orderings remain unchanged. Section~\ref{sec:conclusion} summarizes our findings and discusses limitations and open problems. The appendices provide detailed proofs and additional experimental results.

\section{Preliminaries}
\label{sec:preliminaries}

In this section, we introduce normalized exponential models and the geometric notions needed to analyze their input-space partitions.

\subsection{Normalized Exponential Models}

Let \(d\geq1\) be the input dimension, let \(D\subseteq\mathbb R^d\) be a nonempty connected open input domain, and write \(x\in D\) for an input. Let \(N\geq2\) be the number of normalized weights, and define \([N]:=\{1,\ldots,N\}\). Model parameters belong to a nonempty admissible parameter set \(\Theta\), with a particular choice denoted by \(\theta\in\Theta\). For each \(j\in[N]\), let \(s_{\theta,j}:D\to\mathbb R\) be a real-valued score function. Fix a temperature \(\tau>0\). The standard softmax construction converts these scores into positive weights that sum to one \citep{gao2017properties}.

\begin{definition}[Normalized exponential map]
\label{def:norm_exp_map}
For the scores and temperature specified above, define the normalizer and the normalized weights by
\[
Z_{\theta}^{(\tau)}(x):=\sum_{k=1}^{N}\exp\!\left(\frac{s_{\theta,k}(x)}{\tau}\right),\qquad w_{\theta,j}^{(\tau)}(x):=\frac{\exp\!\left(s_{\theta,j}(x)/\tau\right)}{Z_{\theta}^{(\tau)}(x)},\quad j\in[N].
\]
The corresponding normalized exponential map is the vector-valued function $w_{\theta}^{(\tau)}(x):=\left(w_{\theta,1}^{(\tau)}(x),\ldots,w_{\theta,N}^{(\tau)}(x)\right)$. Its values lie in the open probability simplex
\[
\Delta_{N-1}^{\circ}:=\left\{p=(p_1,\ldots,p_N)\in\mathbb R^N:p_j>0\ \text{for every }j\in[N],\quad\sum_{j=1}^{N}p_j=1\right\}.
\]
\end{definition}

The parameter set \(\Theta\) specifies which score functions can be realized and how their parameters are shared. An important case is that of affine scores, $s_{\theta,j}(x)=a_{\theta,j}^{\top}x+b_{\theta,j}$, where \(a_{\theta,j}\in\mathbb R^d\) and \(b_{\theta,j}\in\mathbb R\) are determined by \(\theta\). We also consider polynomial scores of total degree at most \(q\), where \(q\geq1\) is an integer, and scores obtained through compositions of normalized exponential maps.

At any fixed temperature \(\tau>0\), continuous score functions yield a continuous weight map. The affine and polynomial scores introduced above satisfy a stronger regularity condition. They are real analytic in \(x\), meaning that they admit convergent power-series representations locally around every input. Since the exponential function is real analytic and the normalizer is strictly positive, real-analytic scores yield a real-analytic weight map. This property is preserved under finite compositions.

\subsection{Geometric and Topological Preliminaries}

To describe input-space partitions, we use connected components and level sets. All subsets of Euclidean spaces carry their relative Euclidean topology. For a topological space \(X\), let \(\pi_0(X)\) denote its set of connected components, and write $b_0(X):=|\pi_0(X)|$ for their number, where \(|\cdot|\) denotes cardinality. A connected component is a maximal connected subset. In particular, every connected component of an open subset of \(\mathbb R^d\) is open and therefore has nonempty interior. To obtain the relative-weight regions, we remove from \(D\) all comparison level sets that do not coincide with \(D\) and take the connected components of the remainder.

\begin{definition}[Level set and regular value]
Let \(g:D\to\mathbb R\) be a function and let \(c\in\mathbb R\). Its level set at \(c\) is $g^{-1}(\{c\}):=\{x\in D:g(x)=c\}$. If \(g\) is smooth (infinitely differentiable), we call \(c\) a regular value if $\nabla_x g(x)\neq0\quad \text{for every }x\in g^{-1}(\{c\})$, where \(\nabla_x g\) denotes the gradient with respect to the input coordinates \citep{lee2012introduction}.
\end{definition}

Every level set of a continuous function is closed relative to \(D\). When \(c\) is a regular value and the level set is nonempty, the regular level set theorem makes it a smooth embedded hypersurface of dimension \(d-1\) \citep{lee2012introduction}. Thus, it consists locally of smooth curves in two input dimensions and smooth surfaces in three input dimensions. Nonlinear functions can produce curved hypersurfaces. For affine functions, the corresponding geometry is described by hyperplane arrangements.

\begin{definition}[Hyperplane arrangement and chambers]
Let \(\mathcal I\) be a finite index set. For each \(\alpha\in\mathcal I\), choose a nonzero normal vector \(n_\alpha\in\mathbb R^d\) and an offset \(\beta_\alpha\in\mathbb R\), and define the affine hyperplane $H_\alpha:=\{x\in\mathbb R^d:n_\alpha^\top x=\beta_\alpha\}$. The family $\mathcal A:=\{H_\alpha\}_{\alpha\in\mathcal I}$ is a hyperplane arrangement. Its chambers in \(D\) are the connected components $\pi_0\!\left(D\setminus\bigcup_{\alpha\in\mathcal I}H_\alpha\right)$ of the complement of its hyperplanes in the input domain
\citep{orlik1992arrangements,stanley2007introduction}.
\end{definition}

These chambers are open and full-dimensional. When \(D\) is convex, each chamber is also convex. More generally, deleting a finite family of closed level sets from \(D\) leaves an open complement whose connected components provide the regions to be counted. The same partition can sometimes be analyzed more easily after a change of coordinates.

\begin{remark}[Smooth changes of coordinates]
For any map \(f:X\to Y\) and any subset \(B\subseteq Y\), the inverse image of \(B\) is \(f^{-1}(B):=\{x\in X:f(x)\in B\}\). This definition does not require \(f\) to be invertible. Let \(E\subseteq\mathbb R^d\) be open. A diffeomorphism \(\Phi:D\to E\) is a smooth bijection with a smooth inverse. For any subset \(B\subseteq E\), the restriction of \(\Phi\) gives a homeomorphism between \(\Phi^{-1}(B)\) and \(B\), and hence $b_0\!\left(\Phi^{-1}(B)\right)=b_0(B)$. Thus, a smooth invertible change of coordinates preserves the number of connected regions, even when it changes the shapes of their boundaries \citep{lee2012introduction}.
\end{remark}

\section{Expressivity through Relative Weight Allocation}
\label{sec:log-ratio-counting}

In this section, we develop the mathematical foundations of \emph{expressivity through relative weight allocation}, the paradigm introduced in Definition \ref{def:express_paradigm}. We first show how the choice of weight comparisons determines which changes in allocation separate connected input regions. We then develop \emph{log-ratio region counting} as a geometric tool for counting exactly these regions. For normalized exponential models, this tool expresses every comparison directly in terms of the scores at finite temperature. We use this representation to derive general bounds on the number of regions a model family can realize.

\subsection{Relative Weight Comparisons and Input Regions}
\label{sec:relative-weight-regions}

Suppose that one weight exceeds another throughout the input domain. The ordering alone leaves open whether the leading weight barely exceeds the other or exceeds it by a large factor. A decision that requires a sufficiently large lead can therefore change even when every weight retains its rank. To capture such changes, we specify how large a lead the comparison should distinguish.

Let \(D\subseteq\mathbb R^d\) be a nonempty connected open set and let \(\mathcal F=\{w_\theta:\theta\in\Theta\}\) be a family of continuous maps from \(D\) to the open probability simplex \(\Delta_{N-1}^{\circ}\), with \(N\geq2\). As in Section~\ref{sec:introduction-contributions}, fix a finite set of factors \(\Gamma\subset(0,\infty)\) containing \(1\). For each \(1\leq j<k\leq N\) and \(\gamma\in\Gamma\), we compare \(w_{\theta,j}(x)\) with \(\gamma w_{\theta,k}(x)\). The factor \(1\) records the ordering of the pair. The other factors set thresholds for the ratio \(w_{\theta,j}(x)/w_{\theta,k}(x)\). The convention \(j<k\) fixes the numerator. If \(\Gamma\) contains the reciprocal of each of its elements, reversing the order of a pair leaves the partition unchanged. We keep \(\Gamma\) fixed as the parameters vary.

\begin{example}[Relative preference within a fixed ordering]
Take \(\Gamma=\{1/2,1,2\}\) and write \(u=w_{\theta,j}(x)/w_{\theta,k}(x)\). Away from the three equality levels, the comparisons distinguish four ranges, $u<\tfrac12,\quad \tfrac12<u<1,\quad 1<u<2,\quad u>2$. In the last two ranges, \(w_{\theta,j}>w_{\theta,k}\). Only the last range satisfies \(w_{\theta,j}>2w_{\theta,k}\). A rule requiring this larger advantage distinguishes inputs that have the same ordering.
\end{example}

To locate the inputs at which a comparison can change, we consider its equality set for fixed \(\theta\), $E_{\theta,jk}(\gamma):=\{x\in D:w_{\theta,j}(x)=\gamma w_{\theta,k}(x)\}$. If \(E_{\theta,jk}(\gamma)=D\), the equality holds at every input and cannot separate any two inputs. Omitting these persistent equalities, we obtain the set \(\mathcal S_\theta(\Gamma)\) from Section~\ref{sec:introduction-contributions} and the associated collection of regions,
\[
    \mathcal S_\theta(\Gamma)
    =\bigcup_{\substack{1\leq j<k\leq N,\ \gamma\in\Gamma\\
                        E_{\theta,jk}(\gamma)\neq D}}
        E_{\theta,jk}(\gamma),
    \qquad
    \mathcal R_\theta(\Gamma)
    :=\pi_0\!\left(D\setminus\mathcal S_\theta(\Gamma)\right).
\]
Here \(\pi_0(X)\) denotes the set of connected components of \(X\), and \(b_0(X)=|\pi_0(X)|\). By continuity, each equality set is closed relative to \(D\). Removing finitely many such sets leaves an open subset of \(\mathbb R^d\), so each region is open. If the weights are real analytic, the difference \(w_{\theta,j}-\gamma w_{\theta,k}\) is also real analytic. Since \(D\) is connected, this difference can vanish on a nonempty open subset only if it vanishes throughout \(D\). Thus every retained equality set has empty interior.

On each region, continuity fixes the sign of every difference \(w_{\theta,j}-\gamma w_{\theta,k}\). Thus each pairwise ratio either satisfies a persistent equality or stays in a single interval of \((0,\infty)\setminus\Gamma\). In particular, the complete ordering, including persistent ties, is fixed throughout the region. The individual weights can still vary within these constraints. A finite set of comparisons gives finitely many combinations of outcomes. A single combination, however, can recur in separate parts of the input domain. Even when a ratio reaches a threshold without crossing it, removing its equality set can separate inputs with identical comparison outcomes.

\begin{example}[Two orderings and three connected regions]
Let \(D=\mathbb R\) and take two normalized exponential weights with scores \(s_{\theta,1}(x)=\tau x^2\) and \(s_{\theta,2}(x)=\tau\) at temperature \(\tau>0\). Their ratio is \(e^{x^2-1}\). For \(\Gamma=\{1\}\), the weights are equal at \(-1\) and \(1\), leaving three regions, $(-\infty,-1),\quad (-1,1),\quad (1,\infty)$. The two outer intervals share the ordering \(w_{\theta,1}>w_{\theta,2}\). The middle interval separates them and has the opposite ordering.
\end{example}

\begin{figure*}[t]
    \centering
    \includegraphics[width=\linewidth]{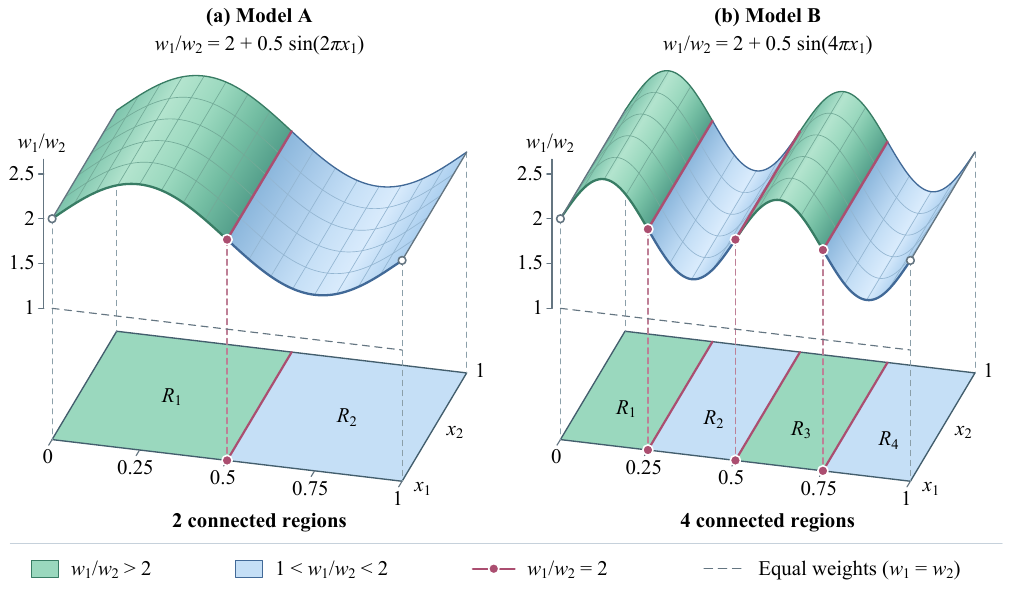}
    \caption{\textbf{Identical weight orderings, different log-ratio region counts.}
    The surfaces show \(w_1/w_2=2+0.5\sin(2\pi m x_1)\) on \(D=(0,1)^2\), with \(m=1\) in (a) and \(m=2\) in (b). Both ratios range from \(1.5\) to \(2.5\), so \(2\) is the only factor in \(\Gamma=\{1/2,1,2\}\) that either ratio attains. The rose lines mark \(w_1=2w_2\), and the dashed guides project them onto the input squares. Green indicates \(w_1>2w_2\) and blue indicates \(w_2<w_1<2w_2\).
    \textbf{(a)} The line \(x_1=1/2\) gives two regions.
    \textbf{(b)} The lines \(x_1=1/4,1/2,3/4\) give four. The blue strip \(R_2\) separates the green strips \(R_1\) and \(R_3\). The surface mesh adds no region boundaries.}
    \label{fig:weight-ordering-regions}
    \Description{Two surfaces stay above one. The first crosses the ratio two once and the second crosses it three times as the first input coordinate increases. The input squares below contain two and four alternating strips.}
\end{figure*}

The same separation can occur even when the complete ordering is fixed throughout \(D\). In Fig.~\ref{fig:weight-ordering-regions}, both maps satisfy \(w_1>w_2\) everywhere, so \(\Gamma=\{1\}\) gives one region for each. With \(\Gamma=\{1/2,1,2\}\), both maps realize the same two strict ratio ranges. The first map realizes each range on a single connected strip. The second realizes each range on two separated strips. The counts are therefore two and four, even though the sets of comparison outcomes agree.

Linear-region counting distinguishes connected domains on which a network computes a fixed affine function \citep{montufar2014number}. Here the comparisons specify which changes in the allocation of weight separate regions. A smooth weight map can cross these comparison levels repeatedly, as Fig.~\ref{fig:weight-ordering-regions} illustrates.

The counts of two and four describe the particular weight maps shown in the figure. To measure the expressivity of a model family, we ask how many connected regions it can realize as the parameters vary, with the input domain and comparison factors held fixed. This is the quantity \(\mathcal C^{\mathrm{rel}}_\Gamma(\mathcal F;D)\) defined in Section~\ref{sec:introduction-contributions}. Finitely many comparison outcomes alone do not guarantee a finite supremum, since the same outcomes can recur in disconnected parts of \(D\). The first step in determining this supremum is therefore to count the connected regions induced jointly by all pairwise comparisons for a fixed \(\theta\).

\subsection{Log-Ratio Region Counting}
\label{sec:log-ratio-tool}

To analyze all pairs simultaneously, we express the comparisons in a common coordinate system. The key observation is that taking logarithms turns multiplicative weight comparisons into affine inequalities in these coordinates while preserving the inputs that satisfy each comparison.

For each pair \(j<k\), write $\ell_{\theta,jk}(x):=\log\frac{w_{\theta,j}(x)}{w_{\theta,k}(x)},\quad\Lambda:=\{\log\gamma:\gamma\in\Gamma\}$. Because the weights are positive and the logarithm is strictly increasing, for every \(\gamma\in\Gamma\) and \(c=\log\gamma\) we have $\operatorname{sgn}\!\left(w_{\theta,j}(x)-\gamma w_{\theta,k}(x)\right)=\operatorname{sgn}\!\left(\ell_{\theta,jk}(x)-c\right)$. In particular, the two descriptions give the same equality set, $H_{\theta,jk}(c):=\{x\in D:\ell_{\theta,jk}(x)=c\}=E_{\theta,jk}(e^c)$. A comparison holds with equality throughout \(D\) in one description exactly when it does so in the other. As in Section~\ref{sec:relative-weight-regions}, we omit equalities that hold throughout \(D\). Let \(\mathcal I_{\theta,\Lambda}\) index the retained comparisons and let \(\mathcal S_{\theta,\Lambda}\) denote the union of their equality sets.
\[
\begin{aligned}
    \mathcal I_{\theta,\Lambda}
    &:=\{(j,k,c):1\leq j<k\leq N,\ c\in\Lambda,\ H_{\theta,jk}(c)\neq D\},\\
    \mathcal S_{\theta,\Lambda}
    &:=\bigcup_{(j,k,c)\in\mathcal I_{\theta,\Lambda}}H_{\theta,jk}(c)
      =\mathcal S_\theta(\Gamma).
\end{aligned}
\]
Thus the collection of \emph{log-ratio regions} \(\mathcal R_{\theta,\Lambda}:=\pi_0(D\setminus\mathcal S_{\theta,\Lambda})\) coincides with \(\mathcal R_\theta(\Gamma)\). Writing \(R_{\theta,\Lambda}:=|\mathcal R_{\theta,\Lambda}|\) and taking the supremum over the same admissible parameters gives
\begin{equation}
\label{eq:relative-log-equivalence}
    \boxed{\mathcal C_\Lambda(\mathcal F;D)
    :=\sup_{\theta\in\Theta} R_{\theta,\Lambda}
    =\mathcal C^{\mathrm{rel}}_\Gamma(\mathcal F;D).}
\end{equation}
This equality holds for every family of continuous positive normalized weights. The choice of \(\Gamma\) determines which changes in allocation we distinguish. Passing to \(\Lambda\) preserves each input region and its interpretation.

In the applications, we specify the resolution of the comparisons by choosing equally spaced log-ratio levels, $\Lambda_{\delta,M}:=\{\nu\delta:\nu\in\mathbb Z,\ -M\leq\nu\leq M\}, \quad \delta>0,\quad M\in\mathbb Z_{\geq0}$, and abbreviate \(\mathcal C_{\Lambda_{\delta,M}}(\mathcal F;D)\) by \(\mathcal C_{\delta,M}(\mathcal F;D)\). These \(2M+1\) levels determine \(2M+2\) open intervals, including two unbounded outer intervals. In each bounded interval the corresponding ratio satisfies
\[
    e^{\nu\delta}
    <\frac{w_{\theta,j}(x)}{w_{\theta,k}(x)}
    <e^{(\nu+1)\delta}
    \qquad (-M\leq\nu<M).
\]
With \(M=0\), the comparisons record only the complete ordering. With \(M=1\) and \(\delta=\log 2\), they recover the four ranges in Section~\ref{sec:relative-weight-regions}. The spacing \(\delta\) is the width of each bounded log-ratio interval, and the extreme levels are \(\pm M\delta\). Increasing \(M\) at fixed \(\delta\) retains all existing levels and adds new ones. Changing \(\delta\) at fixed \(M\) need not refine the partition. Neither change affects the weights.

Having fixed the levels, we now examine the geometry of the corresponding boundaries. Let \(\mathcal H_{jk}(c)\) denote the hyperplane section of the open probability simplex defined by the comparison at level \(c\). Its inverse image under the weight map is the equality set \(H_{\theta,jk}(c)\) in the input domain.
\[
    \mathcal H_{jk}(c)
    :=\{p\in\Delta_{N-1}^{\circ}:p_j=e^c p_k\},
    \quad
    H_{\theta,jk}(c)=w_\theta^{-1}\!\left(\mathcal H_{jk}(c)\right).
\]
The \(\binom N2\) pairwise log-ratios are determined by just \(N-1\) coordinates. Following the classical use of log-ratio coordinates for positive probability vectors \citep{aitchison1982statistical}, take the last weight as a reference and set $\Phi_\theta(x):=\bigl(\ell_{\theta,1N}(x),\ldots,\ell_{\theta,(N-1)N}(x)\bigr)
\in\mathbb R^{N-1}$. For \(y\in\mathbb R^{N-1}\), set \(y_N:=0\) and define the hyperplane $\widehat H_{jk}(c):=\{y\in\mathbb R^{N-1}:y_j-y_k=c\}$. If \(y=\Phi_\theta(x)\), then \(y_j-y_k=\ell_{\theta,jk}(x)\). It follows that
\begin{equation}
\label{eq:comparison-pullback}
    H_{\theta,jk}(c)=\Phi_\theta^{-1}\!\left(\widehat H_{jk}(c)\right).
\end{equation}
For each pair, all levels now give parallel hyperplanes. A single map \(\Phi_\theta\) determines how the entire arrangement partitions the input domain.

For the normalized exponential weights \(w_\theta=w_\theta^{(\tau)}\) of Section~\ref{sec:preliminaries}, the shared normalizer cancels in each ratio. At every fixed temperature \(\tau>0\),
\[
    \ell_{\theta,jk}(x)
    =\frac{s_{\theta,j}(x)-s_{\theta,k}(x)}{\tau},
    \quad
    H_{\theta,jk}(c)
    =\{x\in D:s_{\theta,j}(x)-s_{\theta,k}(x)=\tau c\}.
\]
Thus \(\Phi_\theta\) is the vector of reference score differences divided by \(\tau\). Adding a common function \(g:D\to\mathbb R\) to all scores leaves both the weights and \(\Phi_\theta\) unchanged. Affine score differences give affine comparison equations in the input, whereas nonlinear score differences can give curved or disconnected equality sets.

\subsection{Geometric Counting Principles}
\label{sec:geometric-counting-principles}

Eq.~\eqref{eq:comparison-pullback} separates two questions. \textit{\textbf{Which combinations of strict inequalities for the retained comparisons does \(\Phi_\theta\) realize? For each such combination, how many connected parts of \(D\) realize it?}}

For fixed \(\theta\) and \(\Lambda\), let \(\mathcal A_{\theta,\Lambda}\) be the arrangement of retained hyperplanes in log-ratio space and let \(\mathscr Q_{\theta,\Lambda}\) be its set of chambers.
\[
\begin{aligned}
    \mathcal A_{\theta,\Lambda}
    &:=\{\widehat H_{jk}(c):(j,k,c)\in\mathcal I_{\theta,\Lambda}\}, \quad
    \mathscr Q_{\theta,\Lambda}:=\pi_0\!\left(\mathbb R^{N-1}\setminus
         \bigcup_{\widehat H\in\mathcal A_{\theta,\Lambda}}\widehat H\right).
\end{aligned}
\]
The omitted hyperplanes are precisely those that contain \(\Phi_\theta(D)\). Each chamber is an intersection of open half-spaces and specifies a fixed outcome for every retained comparison. Write \(K_\theta:=|\mathcal A_{\theta,\Lambda}|\) and \(K:=|\Lambda|\binom{N}{2}\), so \(K_\theta\leq K\). Each chamber contributes one input region for every connected component of its inverse image. The following proposition makes this relationship precise.

\begin{proposition}[Geometric counting principle]
\label{prop:geometric-counting}
The number of connected input regions satisfies
\begin{equation}
\label{eq:connected-pullback-count}
    R_{\theta,\Lambda}
    =\sum_{Q\in\mathscr Q_{\theta,\Lambda}}
        b_0\!\left(\Phi_\theta^{-1}(Q)\right),
\end{equation}
where an empty inverse image contributes zero. Let \(P_\theta:=\operatorname{aff}(\Phi_\theta(D))\) be the affine hull of the image, that is, the smallest affine subspace containing \(\Phi_\theta(D)\). Let \(r_\theta:=\dim P_\theta\). If there exists an integer \(B_\theta\geq1\) such that \(b_0(\Phi_\theta^{-1}(Q))\leq B_\theta\) for every chamber \(Q\), then
\[
    R_{\theta,\Lambda}
    \leq B_\theta\sum_{i=0}^{r_\theta}\binom{K_\theta}{i}
    \leq B_\theta\sum_{i=0}^{r_\theta}\binom{K}{i},
\]
with \(\binom{K}{i}=0\) for \(i>K\). The binomial sum bounds the number of chambers that \(\Phi_\theta(D)\) meets, while \(B_\theta\) bounds the number of input regions contributed by each chamber.
\end{proposition}

\begin{remark}[Joint partitions for several weight vectors]
Let \(\Omega\) be a nonempty finite index set. Suppose that each \(\omega\in\Omega\) indexes a positive normalized weight vector with \(N_\omega\geq2\) entries. All vectors are evaluated at the same input \(x\) and parameter choice \(\theta\), and each depends continuously on \(x\). For example, \(\omega\) may specify a layer, an attention head, and a query position. If \(\mathcal S_{\theta,\Lambda}^{\omega}\) denotes the union of the retained equality sets for comparisons within vector \(\omega\), the joint regions are the elements of $\pi_0\!\left(D\setminus\bigcup_{\omega\in\Omega}\mathcal S_{\theta,\Lambda}^{\omega}\right)$. Concatenating the reference log-ratio maps gives a target space of dimension \(\sum_{\omega\in\Omega}(N_\omega-1)\) with at most \(|\Lambda|\sum_{\omega\in\Omega}\binom{N_\omega}{2}\) comparison hyperplanes. Proposition~\ref{prop:geometric-counting} applies to this joint map. Taking the supremum over the shared parameters gives the corresponding expressivity measure.
\end{remark}

For both individual and joint partitions, the geometry of \(\Phi_\theta\) determines how many regions a chamber can contribute. If \(\Phi_\theta\) is affine and \(D\) is convex, each nonempty chamber inverse image is convex. We can therefore take \(B_\theta=1\), and the count equals the number of chambers reached by the map. Since \(D\) is open, \(r_\theta\) is the rank of the linear part of \(\Phi_\theta\). For nonlinear maps, the dimension of the affine hull can differ from the rank of the Jacobian, and a single chamber can contribute several input regions.

\begin{figure*}[t]
    \centering
    \includegraphics[width=\linewidth]{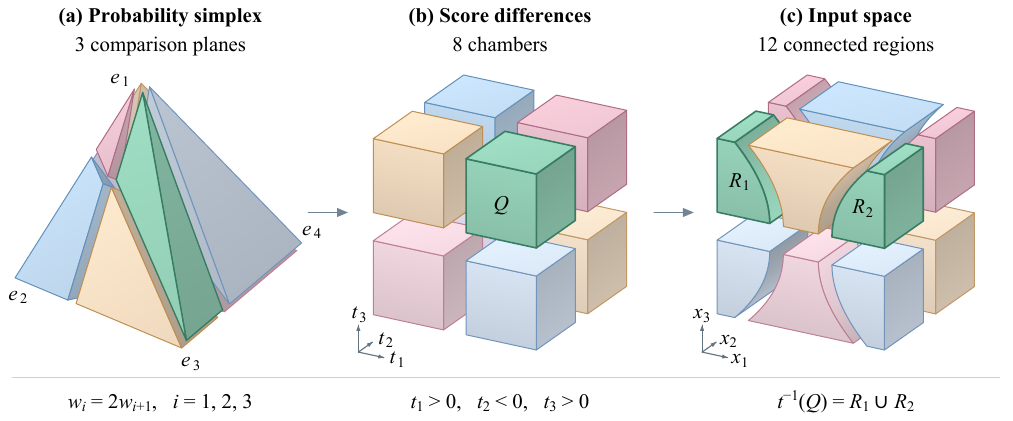}
    \caption{\textbf{How log-ratio region counting works.}
    The weights satisfy \(w_1>w_2>w_3>w_4\) throughout \(D=(-1,1)^3\).
    \textbf{(a)} The weight map meets three comparison planes in the open probability simplex, given by \(w_i=2w_{i+1}\) for \(i=1,2,3\). The vertices \(e_1,\ldots,e_4\) are the standard basis vectors of \(\mathbb R^4\) and are shown to indicate the closure of the simplex.
    \textbf{(b)} In the coordinates \(t_i=2(\log(w_i/w_{i+1})/a-1)\), where \(a=\log 2\), the planes become \(t_i=0\) and divide the displayed cube into eight chambers.
    \textbf{(c)} With \(h(z)=1/4+z^2/2\) and \(t(x)=(x_1^2-h(x_3)^2,x_2,x_3)\), the plane \(t_1=0\) pulls back to the surfaces \(x_1=\pm h(x_3)\). The highlighted chamber \(Q\) has two connected components \(R_1\) and \(R_2\) in its inverse image. Four chambers contribute two regions each and four contribute one each. The pieces are separated slightly for clarity.}
    \label{fig:log-ratio-volumes}
    \Description{Three comparison planes divide the displayed coordinate cube into eight parts. In the input cube, two curved surfaces and two planes produce twelve regions. Two separated green regions map to the same chamber.}
\end{figure*}

Fig.~\ref{fig:log-ratio-volumes} illustrates how eight chambers can give rise to twelve input regions for four weights. Put \(a=\log 2\) and \(\Lambda=\{-a,0,a\}\). To display the arrangement, we use the rescaled adjacent log-ratios \(t_i=2(\ell_{\theta,i,i+1}/a-1)\) for \(i=1,2,3\). This is an invertible affine change of the reference coordinates because \(\ell_{\theta,j4}=\sum_{i=j}^3\ell_{\theta,i,i+1}\). In the displayed cube \((-1,1)^3\), the three adjacent log-ratios lie in \((a/2,3a/2)\). Each nonadjacent log-ratio with \(j<k\) is the sum of at least two adjacent ones and therefore exceeds \(a\). Thus the only comparisons that can change in this cube are \(w_i=2w_{i+1}\) for \(i=1,2,3\). Their three planes divide the cube into eight chambers.

For Fig.~\ref{fig:log-ratio-volumes}~(c), take \(D=(-1,1)^3\), define \(h(z)=1/4+z^2/2\), and set \(t(x)=(x_1^2-h(x_3)^2,x_2,x_3)\). Away from the comparison planes in \(t\)-space, fixing the signs of \(x_2\) and \(x_3\) leaves two possible signs of \(t_1\). The inequality \(t_1<0\) gives one connected band, \(|x_1|<h(x_3)\). The inequality \(t_1>0\) gives two separated bands, \(x_1<-h(x_3)\) and \(x_1>h(x_3)\). Since \(0<h(x_3)<1\), all three bands extend across the entire chosen range of \(x_3\). The four choices of signs for \(x_2,x_3\) therefore give \(4(1+2)=12\) connected input regions.

When the score differences are polynomial, their degree gives us another way to control the total number of regions. A sign condition assigns a sign in \(\{-1,0,1\}\) to each polynomial in a finite family. Its realization is the set of inputs at which all the polynomials have their assigned signs. Bounds on the number of connected components of these realizations \citep{basu2009asymptotically} apply to all comparison outcomes at once, so we can dispense with a separate estimate of \(B_\theta\).

\begin{proposition}[Algebraic comparison boundaries]
\label{prop:algebraic-comparison-bound}
Let \(D=(-1,1)^d\) and fix an integer \(q\geq1\). Let \(\mathcal F=\{w_\theta^{(\tau)}:\theta\in\Theta\}\) be a family of normalized exponential maps as in Definition~\ref{def:norm_exp_map}, with scores \(s_{\theta,j}\) and fixed temperature \(\tau>0\). Suppose that for every \(\theta\in\Theta\) and \(1\leq j<k\leq N\), the score difference \(s_{\theta,j}-s_{\theta,k}\) is the restriction to \(D\) of a polynomial of total degree at most \(q\). Then
\[
    \mathcal C_\Lambda(\mathcal F;D)\leq C_{d,q}K^d,
\]
where \(C_{d,q}>0\) depends only on \(d\) and \(q\).
\end{proposition}

\begin{figure}[t]
    \centering
    \includegraphics[width=\linewidth]{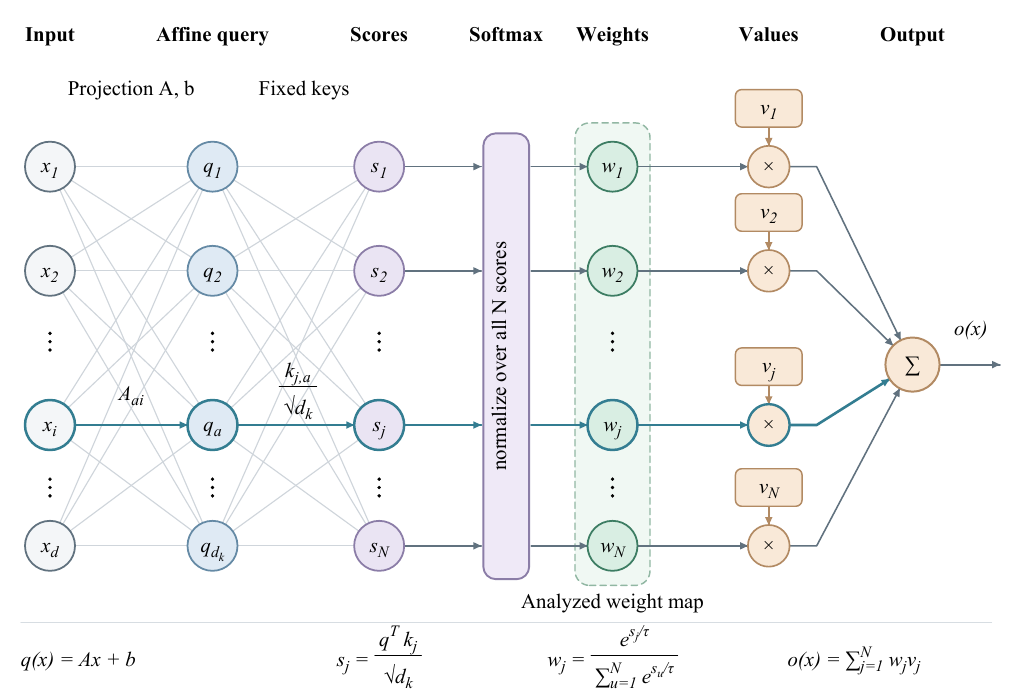}
    \caption{
    \textbf{Single-head softmax attention with fixed keys.} The input is mapped to an affine query, whose comparisons with the keys produce attention scores.
    A shared softmax normalizes all scores jointly. Each resulting weight multiplies its associated value vector, and summation gives the output.
    Green nodes identify the attention weight map analyzed here. The affine query is \(q(x)=Ax+b\), with \(A\in\mathbb R^{d_k\times d}\) and \(b\in\mathbb R^{d_k}\). In \(A_{ai}\) and \(k_{j,a}\), \(i\) indexes an input coordinate, \(a\) a query or key coordinate, and \(j\) a key. Ellipses indicate omitted coordinates or keys, and highlighted edges show selected dependencies.
    Parameter subscripts are omitted.
    }
    \label{fig:softmax-attention-network}
\end{figure}

\begin{remark}[Quadratic comparisons]
Proposition~\ref{prop:algebraic-comparison-bound} bounds the number of connected regions directly in the input space, without requiring a separate estimate for the number of connected components of each chamber's inverse image. For quadratic score differences, \(q=2\) is fixed, so the constant depends only on the input dimension \(d\). The bound also accounts for disconnected regions that share the same comparison outcomes.
\end{remark}

The two counting principles provide upper bounds under different assumptions on the geometry of the score differences. Establishing matching lower bounds requires constructing admissible scores that realize region counts of the same asymptotic order. As Eq.~\eqref{eq:connected-pullback-count} shows, a large region count can arise from reaching many target chambers, from having multiple connected components in the inverse image of a single chamber, or from a combination of both effects. In Section~\ref{sec:applications}, we show how to establish matching bounds under the parameter-sharing constraints of each model.

\section{Applications}
\label{sec:applications}

In this section, we apply the log-ratio counting framework to softmax attention, softmax-gated mixtures of experts, and Gaussian posterior weights. We establish matching upper and lower bounds for each family and explain how the resulting regions describe relative weight allocation. Throughout this section, we use the comparison levels \(\Lambda_{\delta,M}\) from Section~\ref{sec:log-ratio-counting}, with spacing \(\delta>0\) and integer \(M\geq0\). The temperature \(\tau>0\) is fixed. Subscripts on \(\Theta\)-notation indicate the quantities on which the implicit constants may depend.

\subsection{Single-Layer Single-Head Softmax Attention}
\label{sec:single-head}

Softmax attention uses a query to score a set of keys and converts these scores into weights for combining the associated value vectors \citep{vaswani2017attention}. Fig.~\ref{fig:softmax-attention-network} illustrates this computation for a single head with keys fixed with respect to the input.

Consider one attention head with \(N\geq2\) keys and one query varying with the input \(x\in D\), where \(D\subseteq\mathbb R^d\) is a nonempty open convex domain. Let \(d_k\geq1\) be the query and key dimension. Scaled dot-product attention uses the scores
\[
s_{\theta,j}(x)=\frac{q_\theta(x)^\top k_{\theta,j}}{\sqrt{d_k}},\quad j\in[N],
\]
where \(q_\theta:D\to\mathbb R^{d_k}\) is the query map and \(k_{\theta,j}\in\mathbb R^{d_k}\) is the key vector for index \(j\) \citep{vaswani2017attention}. The keys are freely parameterized but remain independent of \(x\). An affine query map gives affine scores $s_{\theta,j}(x)=a_{\theta,j}^\top x+b_{\theta,j}$, where \(a_{\theta,j}\in\mathbb R^d\) and \(b_{\theta,j}\in\mathbb R\) are the resulting coefficients. Normalizing these scores at temperature \(\tau\) gives the weights \(w_{\theta,j}^{(\tau)}\) defined in Section~\ref{sec:preliminaries}. Let \(d_{\mathrm v}\geq1\) be the value dimension and let \(v_j\in\mathbb R^{d_{\mathrm v}}\) be the fixed value vector associated with key \(j\). The usual attention output is $o_\theta(x):=\sum_{j=1}^{N}w_{\theta,j}^{(\tau)}(x)v_j$. Our analysis concerns the normalized attention weights before this value aggregation.

For affine scores, the dimension \(r_\theta\) introduced in Proposition~\ref{prop:geometric-counting} is $r_\theta=\dim\operatorname{span}\{a_{\theta,j}-a_{\theta,N}:1\leq j<N\}\leq\min\{d,N-1\}$. Fix an integer \(1\leq r\leq\min\{d,N-1\}\), and let \(\mathcal T^{\mathrm{aff}}_{N,r}\) be the family of normalized attention weight maps with unrestricted affine coefficients and \(r_\theta\leq r\). The condition \(d_k\geq r+1\) suffices for a single scaled dot-product head to realize every weight map in this family. Subtracting \(s_{\theta,N}(x)\) from all scores leaves the weights unchanged. The resulting score differences can be represented using \(r_\theta\) linear forms and one constant coordinate in the query, with the keys supplying the coefficients and offsets. In both bounds, the keys may vary with the parameters but remain fixed as \(x\) varies.

Write \(K_{\mathrm A}:=(2M+1)\binom N2\) for the number of pair-level comparisons in this application. Their input level sets satisfy
\[
H_{\theta,jk}(c)=\{x\in D:(a_{\theta,j}-a_{\theta,k})^\top x+b_{\theta,j}-b_{\theta,k}=\tau c\},\quad 1\leq j<k\leq N,\quad c\in\Lambda_{\delta,M}.
\]
Each nonempty retained boundary is therefore the intersection of \(D\) with an affine hyperplane. Since \(\Phi_\theta\) is affine and \(D\) is convex, every nonempty chamber inverse image is convex and hence connected, so the geometric counting principle gives the following upper bound.

\begin{theorem}[Attention upper bound]
\label{thm:single-head-upper}
For the family \(\mathcal T^{\mathrm{aff}}_{N,r}\) specified above,
\[
\mathcal C_{\delta,M}(\mathcal T^{\mathrm{aff}}_{N,r};D)\leq\sum_{i=0}^{r}\binom{K_{\mathrm A}}i\leq\left(\frac{\mathrm e K_{\mathrm A}}r\right)^r,
\]
where \(\mathrm e\) is the base of the natural logarithm.
\end{theorem}

\begin{remark}[Effective input directions]
Theorem~\ref{thm:single-head-upper} bounds the region count by a polynomial in \(K_{\mathrm A}\) of degree \(r\), the rank bound on the score differences. Input directions that leave all score differences unchanged do not create additional regions, even when the ambient dimension \(d\) is larger.
\end{remark}

We next establish a matching growth rate using valid attention parameters. The construction generates all comparison boundaries jointly from one set of affine scores.

\begin{theorem}[Attention lower bound]
\label{thm:single-head-lower}
For the same family \(\mathcal T^{\mathrm{aff}}_{N,r}\),
\[
\mathcal C_{\delta,M}(\mathcal T^{\mathrm{aff}}_{N,r};D)\geq\left(\frac{K_{\mathrm A}}{\mathrm e r}\right)^r.
\]
An admissible parameter choice produces at least this many regions.
\end{theorem}

\begin{remark}[Shared-score realizability]
Theorem~\ref{thm:single-head-lower} establishes the same growth order as the upper bound at fixed \(r\), while respecting the dependencies among pairwise score differences. The construction realizes at least the stated number of regions within the same attention family used for the upper bound.
\end{remark}

For fixed \(r\), the upper and lower bounds have the same dependence on \(K_{\mathrm A}\). Their combination gives the following characterization.

\begin{corollary}[Tight attention expressivity]
\label{cor:single-head-tight}
For every fixed \(r\geq1\),
\[
\mathcal C_{\delta,M}(\mathcal T^{\mathrm{aff}}_{N,r};D)=\Theta_r(K_{\mathrm A}^r)=\Theta_r\!\left((M+1)^rN^{2r}\right).
\]
The implicit constants depend only on \(r\), uniformly over \(d\geq r\), \(N\geq r+1\), \(M\geq0\), and \(\delta,\tau>0\).
\end{corollary}

\begin{remark}[Attention expressivity and weight allocation]
Corollary~\ref{cor:single-head-tight} quantifies the contributions of key count and comparison detail through the factors \(N^{2r}\) and \((M+1)^r\). At fixed \(M\), consider new values \(\delta',\tau'>0\). Multiplying every score by \(\tau'\delta'/(\tau\delta)\) preserves the rank and maps each comparison at level \(\nu\delta\) to one with the same outcome at level \(\nu\delta'\). This rescaling is reversible because the coefficients are unrestricted in magnitude. Thus the maximum is independent of \(\delta\) and \(\tau\), although either value can change the partition of a fixed head.
\end{remark}

The new insight is that attention expressivity includes changes in relative weighting within a fixed key ordering. Two inputs can have the same winning key and complete ordering but induce very different relative attention weights. Nonzero comparison levels can separate such inputs into different regions, each specifying ranges of pairwise probability ratios. The tight bound therefore quantifies how many connected regions of relative weight allocation the head can create. This connects geometric expressivity directly to how attention adjusts information weighting across inputs, an interpretation that ordinary linear-region counts do not directly provide.

\begin{example}[Same ordering, different relative weights]
Consider a fixed two-key attention head with scalar input \(x\in D=(-3,3)\), temperature \(\tau=1\), and scores \(s_1(x)=x\) and \(s_2(x)=0\). Let \(w_1(x)\) and \(w_2(x)\) denote its attention probabilities. Choose \(M=1\) and \(\delta=\log 2\), giving \(\Lambda_{\delta,M}=\{-\log 2,0,\log 2\}\). At the inputs \(x_A:=\log(3/2)\) and \(x_B:=\log 9\), exact softmax gives $(w_1(x_A),w_2(x_A))=(3/5,2/5),\quad (w_1(x_B),w_2(x_B))=(9/10,1/10)$. Both inputs have the same winning key and ordering, but their relative weights satisfy $1<\frac{w_1(x_A)}{w_2(x_A)}=\frac32<2<\frac{w_1(x_B)}{w_2(x_B)}=9$. Since \(\log(w_1(x)/w_2(x))=x\), the two inputs belong to the distinct log-ratio regions \((0,\log 2)\) and \((\log 2,3)\). The partition thus distinguishes a relatively balanced allocation from a stronger preference for the first key, although the ordering never changes between these inputs.
\end{example}

\subsection{Softmax-Gated Mixture-of-Experts}
\label{sec:moe-gating}

\begin{figure}[t]
    \centering
    \includegraphics[width=\linewidth]{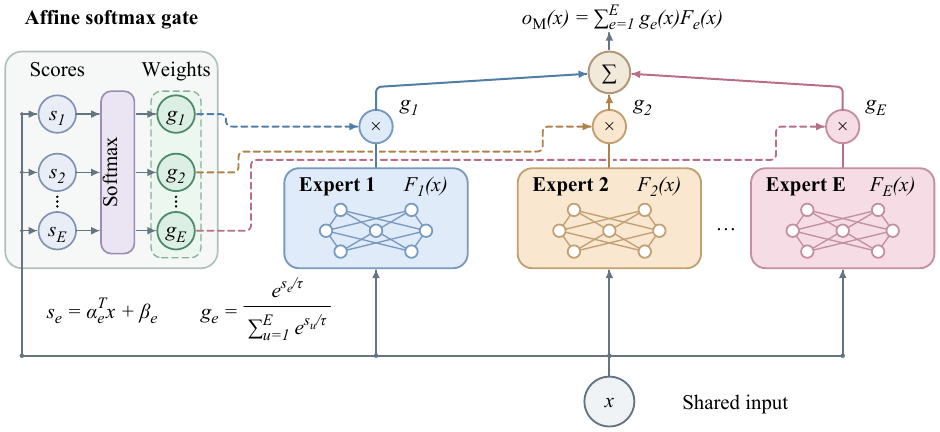}
    \caption{
    \textbf{Dense softmax-gated mixture of experts.} The same input is supplied to an affine gate and all expert functions. A shared softmax converts the gate scores into scalar weights. Colored dashed lines carry these weights to the corresponding expert outputs, which are multiplied and summed. Green nodes identify the gate weight map analyzed here. Expert networks are schematic, and ellipses indicate omitted experts and their corresponding gate coordinates.
    Parameter subscripts are omitted.
    }
    \label{fig:softmax-moe-network}
\end{figure}

The same weight-comparison geometry applies to a mixture of experts (MoE), which evaluates several expert functions on the same input and combines their outputs using gate weights \citep{jacobs1991adaptive}. We consider a dense softmax gate with affine scores, so every expert contributes to the weighted sum. Fig.~\ref{fig:softmax-moe-network} illustrates this computation.

Let \(E\geq2\) be the number of experts, and retain the nonempty open convex domain \(D\subseteq\mathbb R^d\). For each expert index \(e\in\{1,\ldots,E\}\), let \(\alpha_e\in\mathbb R^d\) and \(\beta_e\in\mathbb R\) be unrestricted coefficients. Collect these coefficients in \(\vartheta:=((\alpha_e,\beta_e))_{e=1}^{E}\), and define the gate weights at temperature \(\tau>0\) by
\[
g_{\vartheta,e}^{(\tau)}(x)=\frac{\exp((\alpha_e^\top x+\beta_e)/\tau)}{\sum_{u=1}^{E}\exp((\alpha_u^\top x+\beta_u)/\tau)}.
\]
Let \(F_e(x)\) denote expert \(e\)'s output, with all expert outputs taking values in a common vector space. The mixture output is $o_{\mathrm M}(x):=\sum_{e=1}^{E}g_{\vartheta,e}^{(\tau)}(x)F_e(x)$. We apply the region-counting framework to the gate weight map, which determines how strongly each expert is weighted relative to the others.

To analyze the gate weight map, we use its pairwise log-ratios:
\[
\log\frac{g_{\vartheta,e}^{(\tau)}(x)}{g_{\vartheta,f}^{(\tau)}(x)}=\frac{(\alpha_e-\alpha_f)^\top x+\beta_e-\beta_f}{\tau},\quad e\neq f,
\]
where \(f\in\{1,\ldots,E\}\) is another expert index. Thus the gate induces the same type of affine comparison arrangement as the attention model. Define \(\rho_\vartheta:=\dim\operatorname{span}\{\alpha_e-\alpha_E:1\leq e<E\}\). For an integer \(1\leq r_{\mathrm g}\leq\min\{d,E-1\}\), let \(\mathcal M^{\mathrm{gate}}_{E,r_{\mathrm g}}\) be the family of these gate weight maps with \(\rho_\vartheta\leq r_{\mathrm g}\). Set \(K_{\mathrm M}:=(2M+1)\binom E2\). The gate family and the corresponding affine attention family contain exactly the same normalized weight maps, giving the following consequence.

\begin{figure}[t]
    \centering
    \includegraphics[width=\linewidth]{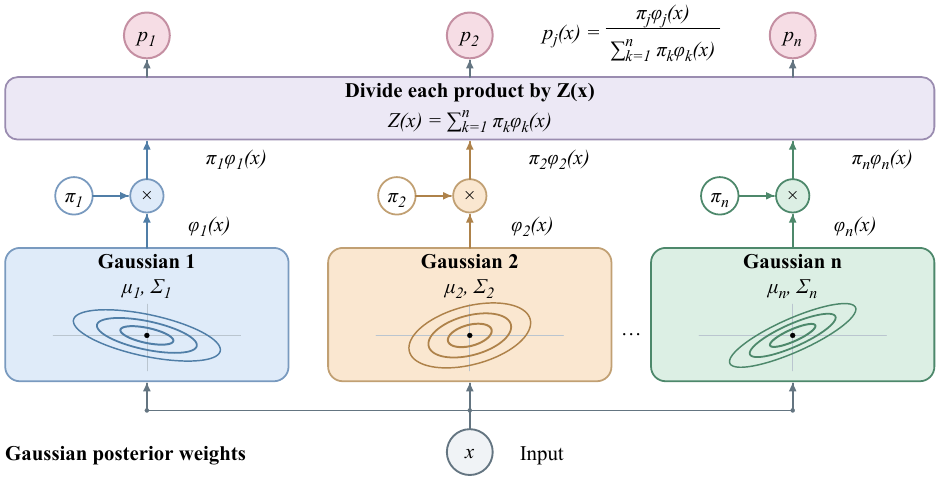}
    \caption{
    \textbf{Gaussian posterior weight computation.} Each component evaluates the input \(x\), and its density is multiplied by its mixing proportion. Dividing these products by their common sum \(Z(x)\) gives the posterior probabilities shown in pink. Ellipses illustrate schematic two-dimensional component density contours. Intermediate components and parameter subscripts are omitted.
    }
    \label{fig:gaussian-posterior-weights}
\end{figure}

\begin{corollary}[Tight MoE gate expressivity]
\label{cor:moe-gating-tight}
For the family \(\mathcal M^{\mathrm{gate}}_{E,r_{\mathrm g}}\),
\[
\left(\frac{K_{\mathrm M}}{\mathrm e r_{\mathrm g}}\right)^{r_{\mathrm g}}\leq\mathcal C_{\delta,M}(\mathcal M^{\mathrm{gate}}_{E,r_{\mathrm g}};D)\leq\sum_{i=0}^{r_{\mathrm g}}\binom{K_{\mathrm M}}i,
\]
where \(\mathrm e\) is the base of the natural logarithm. Consequently, for fixed \(r_{\mathrm g}\),
\[
\mathcal C_{\delta,M}(\mathcal M^{\mathrm{gate}}_{E,r_{\mathrm g}};D)=\Theta_{r_{\mathrm g}}\!\left((M+1)^{r_{\mathrm g}}E^{2r_{\mathrm g}}\right),
\]
with implicit constants depending only on \(r_{\mathrm g}\).
\end{corollary}

\begin{remark}[Expert allocation]
Corollary~\ref{cor:moe-gating-tight} shows that the same geometric law governs attention preferences and affine expert allocation. The new insight for MoE gating is that a fixed expert ranking can hide changes in how strongly the gate weights one expert relative to another. Nonzero comparison levels can make these changes visible as different input regions, each describing ranges of relative expert weights. The tight count therefore measures the spatial complexity of soft expert allocation, including changes that preserve the expert ordering. It concerns the gate weight map. The expert functions additionally determine the final mixture output.
\end{remark}

\subsection{Gaussian Posterior Weights}
\label{sec:gaussian-posterior}

The preceding applications have affine comparison boundaries. We now consider Gaussian mixtures, which represent a distribution as a weighted sum of Gaussian component densities. Given an observation, the posterior weights give the probabilities that it came from each component \citep{bishop2006pattern}. Their comparison boundaries can be quadratic, extending the analysis beyond affine comparisons.

For this application, take \(D=(-1,1)^d\) and let \(n\geq2\) be the number of Gaussian components. For each component index \(j\in\{1,\ldots,n\}\), choose a mean \(\mu_j\in\mathbb R^d\), a symmetric positive-definite covariance matrix \(\Sigma_j\in\mathbb R^{d\times d}\), and a mixing proportion \(\pi_j>0\), with \(\sum_{j=1}^{n}\pi_j=1\). Write \(\xi:=((\pi_j,\mu_j,\Sigma_j))_{j=1}^{n}\) for these parameters. For an observation \(x\in D\), the component density and posterior weight are
\[
\varphi_{\xi,j}(x)=\frac{\exp\!\left(-\frac12(x-\mu_j)^\top\Sigma_j^{-1}(x-\mu_j)\right)}{(2\pi)^{d/2}(\det\Sigma_j)^{1/2}},\qquad p_{\xi,j}(x)=\frac{\pi_j\varphi_{\xi,j}(x)}{\sum_{k=1}^{n}\pi_k\varphi_{\xi,k}(x)}.
\]
The posterior weights are also known as component responsibilities. Fig.~\ref{fig:gaussian-posterior-weights} illustrates their computation: each Gaussian component evaluates the same observation, its density is multiplied by its mixing proportion, and the resulting products are divided by their common sum. The pink nodes identify the posterior weight map analyzed here. Let \(\mathcal G_{n,d}\) denote the family of these maps as all admissible parameters vary.

At the fixed temperature \(\tau\), the scores \(s^{\mathrm G}_{\xi,j}(x):=\tau\log(\pi_j\varphi_{\xi,j}(x))\) recover the posterior weights exactly because \(\exp(s^{\mathrm G}_{\xi,j}(x)/\tau)=\pi_j\varphi_{\xi,j}(x)\). Thus the posterior weights are independent of \(\tau\) under this parameterization. For distinct component indices \(j,k\), the posterior log-ratio is
\[
\log\frac{p_{\xi,j}(x)}{p_{\xi,k}(x)}=\log\frac{\pi_j}{\pi_k}-\frac12\log\frac{\det\Sigma_j}{\det\Sigma_k}-\frac12(x-\mu_j)^\top\Sigma_j^{-1}(x-\mu_j)+\frac12(x-\mu_k)^\top\Sigma_k^{-1}(x-\mu_k).
\]
This is a polynomial of total degree at most two. Shared covariances cancel its quadratic part, whereas different covariances can produce curved comparison boundaries. Define $K_{\mathrm G}:=(2M+1)\binom n2,\quad r_{\mathrm G}:=\min\{d,n-1\}$. The two counting principles provide complementary upper bounds. When \(n\geq d+1\), Proposition~\ref{prop:algebraic-comparison-bound} controls the quadratic boundaries directly in the input space. When \(n\leq d\), each chamber restricts each pairwise log-ratio to a single interval determined by the retained levels. Only the finite endpoints impose inequalities, at most two per pair. Including the \(2d\) inequalities defining \(D\), the chamber's inverse image is described by at most \(n(n-1)+2d\leq d(d+1)\) strict polynomial inequalities of degree at most two. By the polynomial sign-condition bound, the number of connected components of each inverse image is therefore bounded by a constant depending only on \(d\). We can now apply Proposition~\ref{prop:geometric-counting}. A shared-covariance subfamily realizes every affine softmax weight map, providing a matching lower bound through Theorem~\ref{thm:single-head-lower}.

\begin{theorem}[Tight Gaussian posterior expressivity]
\label{thm:gaussian-posterior-tight}
For every fixed \(d\geq1\), there exists a constant \(A_d>0\), depending only on \(d\), such that for all \(n\geq2\), \(M\geq0\), and \(\delta>0\),
\[
\left(\frac{K_{\mathrm G}}{\mathrm e r_{\mathrm G}}\right)^{r_{\mathrm G}}\leq\mathcal C_{\delta,M}(\mathcal G_{n,d};(-1,1)^d)\leq A_dK_{\mathrm G}^{r_{\mathrm G}}.
\]
Consequently,
\[
\mathcal C_{\delta,M}(\mathcal G_{n,d};(-1,1)^d)=\Theta_d(K_{\mathrm G}^{r_{\mathrm G}})=\Theta_d\!\left((M+1)^{r_{\mathrm G}}n^{2r_{\mathrm G}}\right).
\]
\end{theorem}

\begin{remark}[Posterior expressivity and relative support]
Theorem~\ref{thm:gaussian-posterior-tight} shows that the growth exponent is \(n-1\) when \(n\leq d\), and reaches the input dimension \(d\) once \(n\geq d+1\). A shared-covariance subfamily already attains the same asymptotic order. Allowing unequal covariances can therefore change region shapes and connectivity without changing this order for the maximal count at fixed \(d\).
\end{remark}

For Gaussian mixtures, the new insight is that two observations can have the same most probable Gaussian component and the same posterior ranking, yet differ in how strongly the model favors one component over another. Each region records ranges of posterior probability ratios, showing how much more likely an observation is to come from one Gaussian component than another. A nonzero comparison level distinguishes two observations with the same ranking if their log-ratios for a given pair lie on opposite sides of that level. Disconnected regions are counted separately even when their ratio ranges agree.

\begin{example}[Same posterior ordering, different relative support]
Take \(d=n=2\) and \(D=(-1,1)^2\). Consider two Gaussian components with mixing proportions \(\pi_1=\pi_2=1/2\), means \(\mu_1=\mu_2=0\), and covariance matrices \(\Sigma_1=I_2\) and \(\Sigma_2=I_2/9\), where \(I_2\) is the two-dimensional identity matrix. Write \(p_1(x)\) and \(p_2(x)\) for their posterior weights at \(x=(x_1,x_2)\in D\). Their log-ratio is $\ell_{12}(x):=\log\frac{p_1(x)}{p_2(x)}=-\log 9+4(x_1^2+x_2^2)$. Choose \(M=1\) and \(\delta=1\), so that \(\Lambda_{\delta,M}=\{-1,0,1\}\). The comparison boundaries are $x_1^2+x_2^2=\frac{\log 9+c}{4},\quad c\in\{-1,0,1\}$. These are three nested circles lying inside \(D\), whose complement has four connected regions. For the inputs \(x_A:=(4/5,0)\) and \(x_B:=(19/20,0)\), $0<\ell_{12}(x_A)=\frac{64}{25}-\log 9<1<\ell_{12}(x_B)=\frac{361}{100}-\log 9$. Both inputs have \(p_1>p_2\), but their posterior ratios lie in different threshold intervals. The example therefore shows how curved comparison boundaries distinguish relative posterior support within the same component ordering.
\end{example}

\section{Experiments}
\label{sec:experiments}

In this section, we evaluate the interpretability of our proposed paradigm by examining how attention weights vary across neighboring image patches and how class probabilities change across successive sentence prefixes. In both settings, we measure how much pairwise weight ratios change and identify where they cross prescribed thresholds even when the complete ordering of the weights remains fixed.

\subsection{Experimental Setup}
\label{sec:experimental-setup}

\subsubsection{Images.}
We select 42 images from the COCO 2017 validation set \citep{lin2014coco}. Each image contains at least one person and one bicycle, each covering at least \(1\%\) of the image area. We exclude images with crowd annotations for either category. In increasing order of image ID, we use the first eight images to construct the keys and the remaining 34 for evaluation.

We resize each image to \(224\times224\) pixels and use a frozen DINOv2 Vision Transformer (ViT-S/14) encoder \citep{oquab2023dinov2} to extract a \(16\times16\) grid of patch features. We normalize each feature to unit Euclidean norm. We build a separate softmax attention head on these features. We label each reference patch as \emph{Person} (\(P\)) or \emph{Bicycle} (\(B\)) if its center lies in the corresponding instance mask, and as \emph{Other} (\(O\)) otherwise. If multiple masks cover the center, we use the label of the instance with the smallest annotated area. For each category \(j\in\{P,B,O\}\), we average its unit-normalized patch features across the eight reference images and normalize the resulting vector to obtain a fixed key \(k_j\). Let \(q_i\) denote the unit-normalized feature at patch position \(i\) in an evaluation image. We use the dot product of the unit vectors as the score. Relative to the convention in Section~\ref{sec:single-head}, we absorb the factor \(1/\sqrt{d_k}\) into the temperature. At temperature \(\tau=0.07\), the head assigns weight
\[
w_{i,j}=\frac{\exp(q_i^\top k_j/\tau)}{\sum_{u\in\{P,B,O\}}\exp(q_i^\top k_u/\tau)}
\]
to key \(j\).

\subsubsection{Text.}
We use the sentence-level splits of the Stanford Sentiment Treebank \citep{socher2013recursive} distributed as \texttt{SetFit/sst5}. We merge the two positive labels and the two negative labels and retain the neutral label. After removing four training sentences whose tokenized sequences also occur in the validation or test set, we have \(8{,}540\) training sentences, \(1{,}101\) validation sentences, and \(2{,}210\) test sentences.

We encode each sentence with the frozen \texttt{all-MiniLM-L6-v2} encoder \citep{jacmMiniLMCheckpoint}. We average the final hidden states over all nonpadding positions and normalize the resulting \(384\)-dimensional vector to unit Euclidean norm. On complete training sentences, we fit an affine softmax classifier by minimizing the sum of the cross-entropy losses plus \(\lVert W\rVert_F^2/(2C)\), where \(W\) is the classifier's weight matrix and \(C>0\) controls the regularization strength. We leave the bias unpenalized. Among \(C\in\{0.1,1,10,100\}\), \(C=1\) yields the lowest validation log loss.

To examine how the class probabilities change as a sentence unfolds, we evaluate every nonempty prefix of each test sentence. Each step adds one whitespace-delimited token from the dataset, including punctuation when it appears as a separate token. We encode each of the resulting \(42{,}405\) prefixes independently so that the encoder sees no subsequent tokens. At each prefix, the fixed classifier applies softmax at temperature \(\tau=1\). We use the resulting positive (\(P\)), neutral (\(U\)), and negative (\(N\)) class probabilities as the three weights.

\subsubsection{Comparison rules.}
At each image patch or sentence prefix, we apply three rules to the same weight vector. The first records which key or class has the largest weight. The second records the complete ordering of the three weights. For the third, we set \(\delta=\log 2\) and \(M=1\), giving \(\Lambda_{\delta,M}=\{-\log 2,0,\log 2\}\). For each pair of weights, we record which interval contains their ratio, using \(1/2\), \(1\), and \(2\) as the interval boundaries. These levels distinguish a lead of less than a factor of two from a larger advantage. To illustrate the effect on decisions in the text experiment, we predict the leading class if its probability exceeds twice that of the runner-up and defer otherwise.

We use unrounded scores for all comparisons. We ignore comparison equalities that hold throughout an image grid or a sentence's entire sequence of prefixes. For the remaining comparisons, we exclude positions with a tie for first place under the first rule, any tie under the second, or a ratio on an interval boundary under the third. At the precision used, none of the \(8{,}704\) evaluation patches or \(42{,}405\) test prefixes met any exclusion criterion.

\subsubsection{Region counting.}
In each image, two patches are adjacent if they share a horizontal or vertical edge. In each sentence, two prefixes are adjacent if one extends the other by a single token. For each rule, we join adjacent positions whenever all recorded comparisons agree. We count each connected component separately, even when the same comparison outcomes recur elsewhere. In text, each component is therefore a maximal run of consecutive prefixes with identical comparison outcomes. These counts describe the partitions induced by the fixed attention head and classifier on the sampled grids and prefix sequences. They do not estimate the number of regions in the continuous feature domain or the maximum over admissible parameters.

\begin{figure*}[t]
    \centering
    \includegraphics[width=\linewidth]{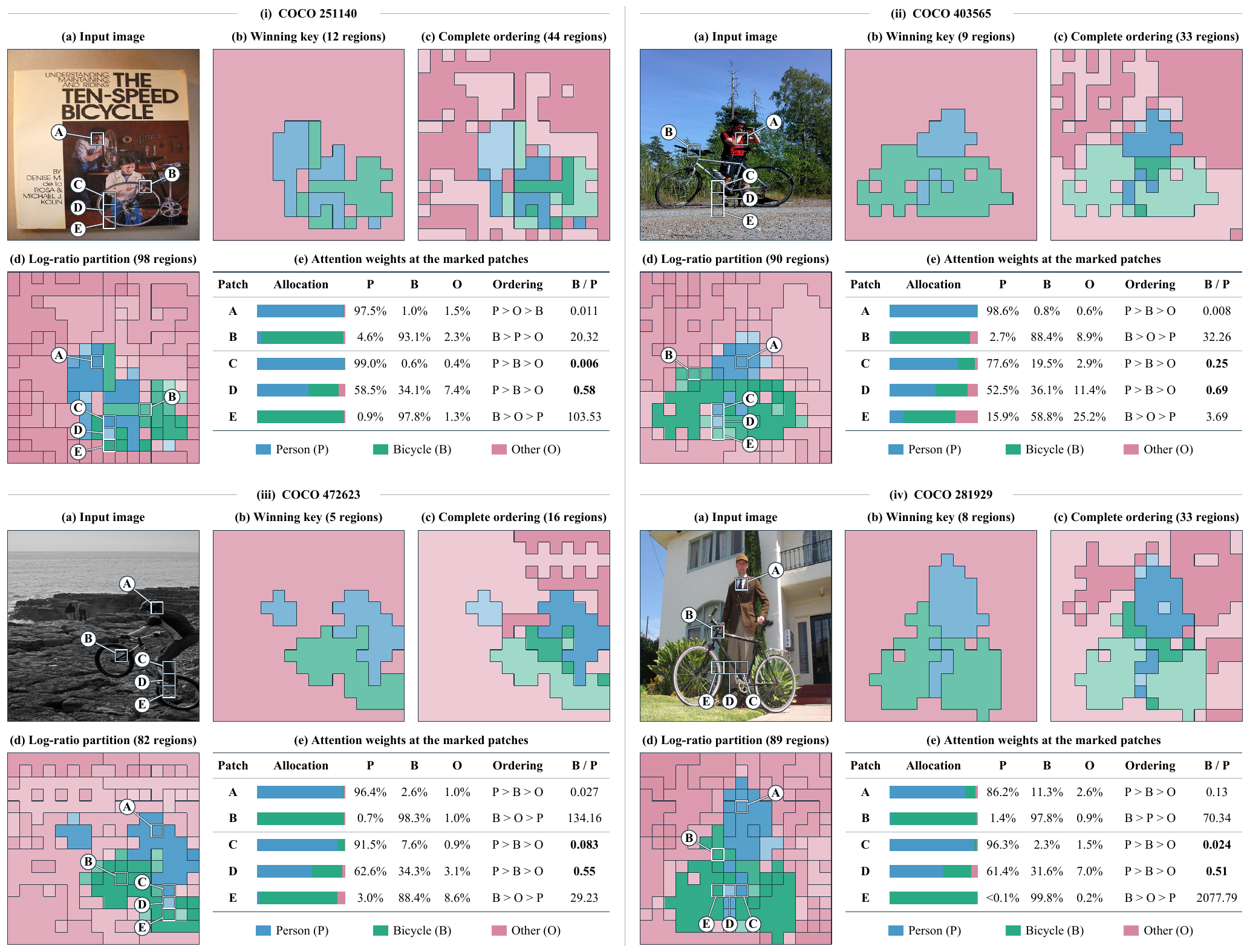}
    \caption{
    \textbf{Relative attention weights across four COCO images.}
    Each group (i)--(iv) shows (a) the input image and the regions induced by (b) the winning key, (c) the complete ordering, and (d) the pairwise log-ratio ranges. Hue identifies the winning key. Shades distinguish the two possible orderings of the remaining keys in (c) and indicate the mean winning weight in (d). Panel (e) gives the weights at patches \(A\)--\(E\). The ratio \(B/P\) is computed from the bicycle and person weights before the percentages are rounded. Read \(C,D,E\) from top to bottom in (i)--(iii) and from right to left in (iv).
    }
    \label{fig:four-cases}
\end{figure*}

\subsection{Results and Analysis}
\label{sec:results-analysis}

Fig.~\ref{fig:four-cases} presents four cases comparing how the winning key, the complete weight ordering, and pairwise log-ratio ranges partition each image. Fig.~\ref{fig:four-cases}~(b) identifies which key receives the most weight, and Fig.~\ref{fig:four-cases}~(c) shows how all three keys rank. Neither partition reveals how strongly one key is favored over another. Our log-ratio partition in Fig.~\ref{fig:four-cases}~(d) captures changes in relative preference strength even when the ordering stays fixed, yielding more connected regions than either alternative in all four cases. Fig.~\ref{fig:four-cases}~(e) illustrates what these additional regions reveal by comparing the weights at three adjacent patches \(C,D,E\) in each image. In all four cases, the person key leads by a wide margin at \(C\). At \(D\), the gap narrows while the ordering remains \(P>B>O\). At \(E\), the bicycle key takes the lead. In case~(ii), for example, the person weight falls from \(77.6\%\) at \(C\) to \(52.5\%\) at \(D\) and \(15.9\%\) at \(E\), while the bicycle weight rises from \(19.5\%\) to \(36.1\%\) and then to \(58.8\%\). In all four cases, \(B/P<1/2\) at \(C\) and \(1/2<B/P<1\) at \(D\). Thus the comparison \(P>2B\) changes its outcome while the ordering remains \(P>B>O\). Of the three partitions, only Fig.~\ref{fig:four-cases}~(d) separates \(C\) from \(D\). Each connected log-ratio region specifies a range of relative weights for every pair of keys. These ranges help explain how a downstream decision based on preference strength can change even when the complete ordering stays fixed. Results for additional cases appear in Appendix~\ref{app:spatial-experiments}.

\begin{figure*}[t]
    \centering
    \includegraphics[width=\linewidth]{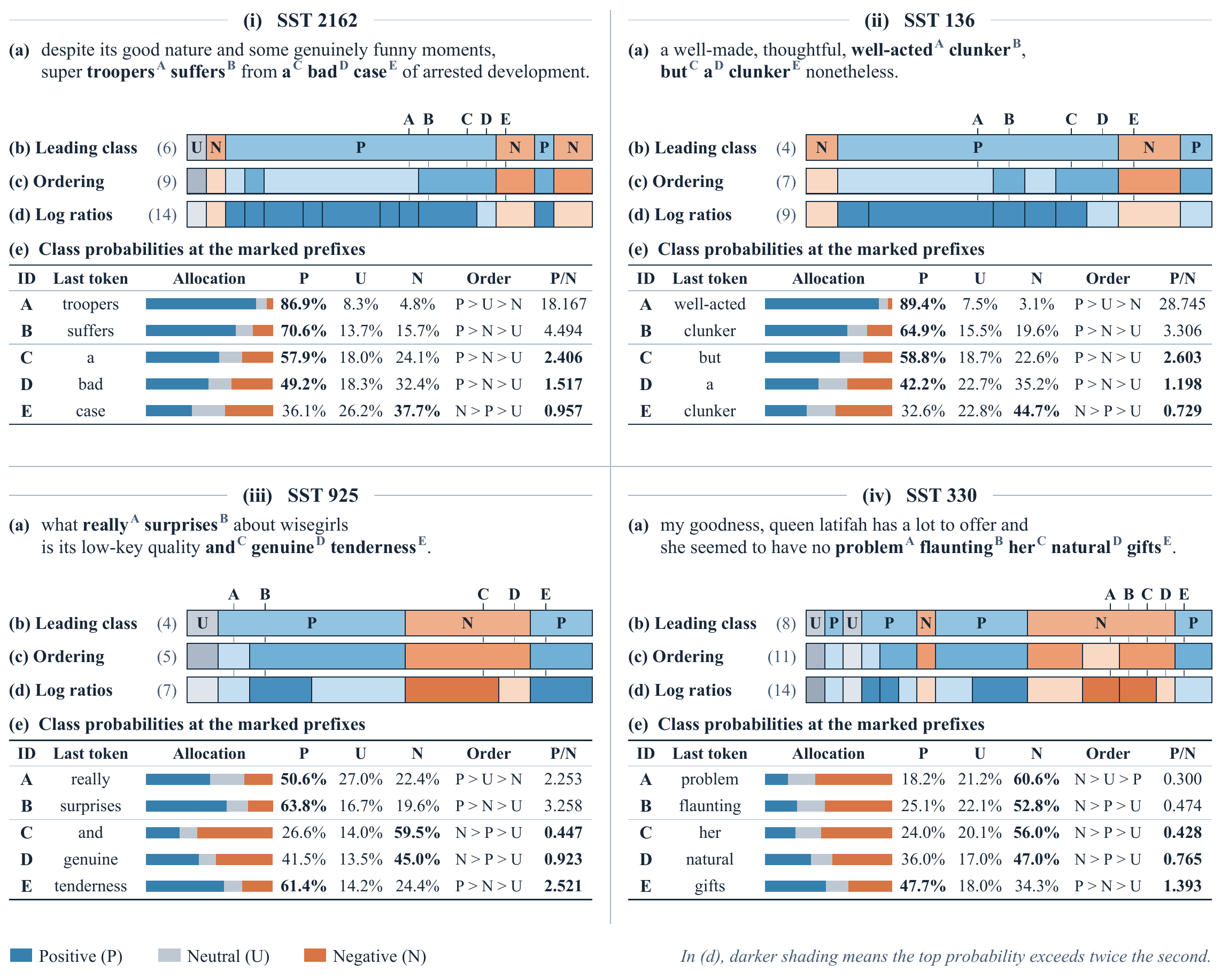}
    \caption{
    \textbf{Relative class probabilities across four SST sentences.}
    Each group (i)--(iv) shows (a) the input sentence and the regions induced by (b) the leading class, (c) the complete ordering, and (d) the pairwise log-ratio ranges. Horizontal positions correspond to successive sentence prefixes. Hue identifies the leading class. Shades distinguish the two possible orderings of the remaining classes in (c) and indicate whether the leading probability exceeds twice that of the runner-up in (d). Panel (e) gives the positive (\(P\)), neutral (\(U\)), and negative (\(N\)) probabilities at the prefixes ending with the tokens marked \(A\)--\(E\). The ratio \(P/N\) is computed before rounding. Note that our aim is to explain how changes in relative class probabilities affect model decisions, regardless of whether the predictions are correct.
    }
    \label{fig:text-prefixes}
\end{figure*}

Fig.~\ref{fig:text-prefixes} compares how the leading class, the complete ordering of class probabilities, and pairwise log-ratio ranges partition the successive prefixes of four sentences. In all four cases, the leading class remains unchanged from \(A\) to \(B\), while the other two classes exchange ranks. Fig.~\ref{fig:text-prefixes}~(c) captures this change, which Fig.~\ref{fig:text-prefixes}~(b) misses. Our log-ratio partition in Fig.~\ref{fig:text-prefixes}~(d) further captures changes in relative probability magnitudes even when the complete ordering remains fixed, yielding more connected regions than either alternative in all four cases. Fig.~\ref{fig:text-prefixes}~(e) illustrates these changes at three consecutive prefixes \(C,D,E\). In cases~(i) and~(ii), the preference gradually shifts from positive to negative, while cases~(iii) and~(iv) exhibit the reverse transition. In case~(i), for example, as the words \emph{bad} and \emph{case} are successively added, the positive probability falls from \(57.9\%\) to \(49.2\%\) and then to \(36.1\%\), while the negative probability rises from \(24.1\%\) to \(32.4\%\) and then to \(37.7\%\). Accordingly, \(P/N\) decreases from \(2.406\) to \(1.517\) and then to \(0.957\). The comparison \(P>2N\) therefore changes its outcome from \(C\) to \(D\) while the ordering remains \(P>N>U\). The negative class takes the lead only at \(E\). Only the log-ratio partition separates all three prefixes. These results confirm that our paradigm captures changes in model decisions induced by variations in relative class probabilities, even when the complete probability ordering remains unchanged.

\section{Conclusion and Open Problems}
\label{sec:conclusion}

In this work, we proposed \textbf{expressivity through relative weight allocation}, a new paradigm that extends expressivity analysis beyond function approximation and linear-region counting. This paradigm applies to any normalized exponential model whose weight map is continuous on the input domain. To our knowledge, this is the first geometric measure of expressivity that counts connected input regions according to both the ordering of the weights and the ranges of their pairwise ratios at finite temperature. To make this paradigm concrete, we introduced \textbf{log-ratio region counting}, a new geometric counting tool that expresses each weight-ratio equality as a level set of a pairwise score difference. A weight ratio can reach a threshold without crossing it. We applied this tool to three classes of normalized exponential models. For each class, we established matching upper and lower bounds on the maximum number of log-ratio regions. Our experiments on COCO images and sentences from the Stanford Sentiment Treebank showed that a decision based on relative weights can change even when the complete weight ordering remains fixed. The log-ratio partition revealed where attention weight ratios crossed decision thresholds between neighboring image patches and where class probability ratios did so between successive sentence prefixes. These comparisons help identify when a simplified model must retain information about relative weight magnitudes to reproduce a prescribed decision rule.

Two questions remain open. First, \textbf{\emph{how does the maximum number of connected components in the inverse image of a single comparison chamber grow with network depth?}} One formulation fixes the input domain, sequence length, layer width, number of heads per layer, temperature, and comparison levels. For a given head and query position in the final layer, we take the supremum of \(b_0(\Phi_\theta^{-1}(Q))\) over admissible parameters \(\theta\) and chambers \(Q\in\mathscr Q_{\theta,\Lambda}\) at each depth. The counting method applies to continuous nonlinear scores, but tight bounds for multilayer attention with input-dependent queries and keys require understanding how successive layers affect the connectivity of chamber preimages. Second, \textbf{\emph{when do changes in relative weight allocation lead to distinct predictions in trained models?}} For example, redistributing attention between two keys with identical value vectors leaves their combined contribution unchanged. Comparing the regions that trained models visit on real data with the architectural maximum, and tracing how changes across these regions propagate through aggregation, could reveal how much of this capacity models use and which weight comparisons must be preserved when simplifying attention.

%
\begin{acks}
This research was supported by National Natural Science Foundation of China (No.62476277), Beijing Natural Science Foundation (Z250001), National Key Research and Development Program of China (NO.92570203,NO. 2024YFE0203200), CCF-ALIMAMA TECH Kangaroo Fund(No.CCF-ALIMAMA OF 2024008), and Huawei-Renmin University joint program on Information Retrieval. We also acknowledge the support provided by the fund for building worldclass universities (disciplines) of Renmin University of China and by the funds from Beijing Key Laboratory of Big Data Management and Analysis Methods, Gaoling School of Artificial Intelligence, Renmin University of China, from Engineering Research Center of Next-Generation Intelligent Search and Recommendation, Ministry of Education, from Intelligent Social Governance Interdisciplinary Platform, Major Innovation \& Planning Interdisciplinary Platform for the “DoubleFirst Class” Initiative, Renmin University of China, from Public Policy and Decision-making Research Lab of Renmin University of China, and from Public Computing Cloud, Renmin University of China.
\end{acks}



\bibliographystyle{ACM-Reference-Format}
\bibliography{sample-base}

\appendix

\section{Proof of the Geometric Counting Principle}
\label{app:geometric-counting}

\begin{proof}[Proof of Proposition~\ref{prop:geometric-counting}]
Fix \(\theta\in\Theta\) and the comparison levels \(\Lambda\). Write
\[
U_\theta:=D\setminus\mathcal S_{\theta,\Lambda},\qquad V_\theta:=\mathbb R^{N-1}\setminus\bigcup_{\widehat H\in\mathcal A_{\theta,\Lambda}}\widehat H.
\]
Eq.~\eqref{eq:comparison-pullback} gives
\[
U_\theta=\Phi_\theta^{-1}(V_\theta)=\bigsqcup_{Q\in\mathscr Q_{\theta,\Lambda}}\Phi_\theta^{-1}(Q),
\]
where \(\bigsqcup\) denotes a disjoint union. The target chambers are open and form a finite partition of \(V_\theta\). Their inverse images are therefore both open and closed relative to \(U_\theta\). Every nonempty connected subset of \(U_\theta\) consequently lies in exactly one chamber inverse image.

Let \(Q\in\mathscr Q_{\theta,\Lambda}\), let \(C\) be a connected component of \(\Phi_\theta^{-1}(Q)\), and let \(R\) be the connected component of \(U_\theta\) containing \(C\). The preceding observation gives
\[
C\subseteq R\subseteq\Phi_\theta^{-1}(Q).
\]
The maximality of \(C\) implies \(R=C\). Conversely, every component of \(U_\theta\) lies in a chamber inverse image and hence belongs to one of its connected components. Thus
\[
\pi_0(U_\theta)=\bigsqcup_{Q\in\mathscr Q_{\theta,\Lambda}}\pi_0\!\left(\Phi_\theta^{-1}(Q)\right),
\]
which yields
\[
R_{\theta,\Lambda}=\sum_{Q\in\mathscr Q_{\theta,\Lambda}}b_0\!\left(\Phi_\theta^{-1}(Q)\right).
\]
This proves Eq.~\eqref{eq:connected-pullback-count}.

Recall that \(P_\theta=\operatorname{aff}(\Phi_\theta(D))\) and \(r_\theta=\dim P_\theta\). For every \(\widehat H\in\mathcal A_{\theta,\Lambda}\), the inclusion \(P_\theta\subseteq\widehat H\) would imply
\[
\Phi_\theta(D)\subseteq P_\theta\subseteq\widehat H,\qquad \Phi_\theta^{-1}(\widehat H)=D,
\]
contradicting the retention rule. Hence each nonempty intersection \(\widehat H\cap P_\theta\) is a proper affine hyperplane in \(P_\theta\).

Define the restricted arrangement and its chambers by
\[
\mathcal A_{\theta,\Lambda}^{P}:=\left\{\widehat H\cap P_\theta:\widehat H\in\mathcal A_{\theta,\Lambda},\ \widehat H\cap P_\theta\neq\varnothing\right\},\qquad \mathscr Q_{\theta,\Lambda}^{P}:=\pi_0\!\left(P_\theta\setminus\bigcup_{J\in\mathcal A_{\theta,\Lambda}^{P}}J\right).
\]
Each nonempty intersection \(Q\cap P_\theta\) is convex and therefore connected. Conversely, each restricted chamber is a connected subset of \(V_\theta\), so it lies in a unique target chamber. The maximality of connected components then gives
\[
\mathscr Q_{\theta,\Lambda}^{P}=\left\{Q\cap P_\theta:Q\in\mathscr Q_{\theta,\Lambda},\ Q\cap P_\theta\neq\varnothing\right\}.
\]

There are at most \(K_\theta\) hyperplanes in the restricted arrangement. The classical hyperplane-arrangement bound gives
\[
\left|\mathscr Q_{\theta,\Lambda}^{P}\right|\leq\sum_{i=0}^{r_\theta}\binom{K_\theta}{i}
\]
\citep{orlik1992arrangements,stanley2007introduction}.

Let
\[
\mathscr Q_{\theta,\Lambda}^{*}:=\left\{Q\in\mathscr Q_{\theta,\Lambda}:Q\cap\Phi_\theta(D)\neq\varnothing\right\}.
\]
Since \(\Phi_\theta(D)\subseteq P_\theta\), the chamber correspondence above implies
\[
\left|\mathscr Q_{\theta,\Lambda}^{*}\right|\leq\left|\mathscr Q_{\theta,\Lambda}^{P}\right|.
\]
Using the assumed bound \(b_0(\Phi_\theta^{-1}(Q))\leq B_\theta\), we obtain
\[
\begin{aligned}
R_{\theta,\Lambda}
&=\sum_{Q\in\mathscr Q_{\theta,\Lambda}^{*}}b_0\!\left(\Phi_\theta^{-1}(Q)\right)\\
&\leq B_\theta\left|\mathscr Q_{\theta,\Lambda}^{*}\right|\\
&\leq B_\theta\left|\mathscr Q_{\theta,\Lambda}^{P}\right|\\
&\leq B_\theta\sum_{i=0}^{r_\theta}\binom{K_\theta}{i}\\
&\leq B_\theta\sum_{i=0}^{r_\theta}\binom Ki.
\end{aligned}
\]
The last inequality follows from \(K_\theta\leq K\) and the monotonicity of binomial coefficients in their upper argument, with \(\binom ai=0\) for \(i>a\).
\end{proof}

\section{Proof of the Algebraic Comparison Bound}
\label{app:algebraic-comparison-bound}

\begin{proof}[Proof of Proposition~\ref{prop:algebraic-comparison-bound}]
Let \(D=(-1,1)^d\), and let \(q\geq1\) be the uniform degree bound in the proposition. Fix \(\theta\in\Theta\). For each retained comparison \((j,k,c)\in\mathcal I_{\theta,\Lambda}\), choose the polynomial \(p_{\theta,jk,c}\in\mathbb R[x_1,\ldots,x_d]\) satisfying
\[
\deg p_{\theta,jk,c}\leq q,\qquad p_{\theta,jk,c}(x)=s_{\theta,j}(x)-s_{\theta,k}(x)-\tau c\quad\text{for every }x\in D.
\]
Then
\[
H_{\theta,jk}(c)=\left\{x\in D:p_{\theta,jk,c}(x)=0\right\}.
\]
The polynomial \(p_{\theta,jk,c}\) is nonzero because \(H_{\theta,jk}(c)\neq D\).

Define
\[
\mathcal P_\theta:=\left\{p_{\theta,jk,c}:(j,k,c)\in\mathcal I_{\theta,\Lambda}\right\}\cup\left\{1+x_i,1-x_i:1\leq i\leq d\right\},\qquad m_\theta:=|\mathcal P_\theta|.
\]
Since \(q\geq1\),
\[
m_\theta\leq|\mathcal I_{\theta,\Lambda}|+2d\leq K+2d,\qquad \deg p\leq q\quad\text{for every }p\in\mathcal P_\theta.
\]

For a sign assignment \(\sigma:\mathcal P_\theta\to\{-1,0,1\}\), define its realization by
\[
V_{\theta,\sigma}:=\left\{x\in\mathbb R^d:\operatorname{sign}(p(x))=\sigma(p)\ \text{for every }p\in\mathcal P_\theta\right\}.
\]
Let \(\mathscr S_\theta\) consist of the assignments satisfying
\[
\sigma(p)\in\{-1,1\}\quad\text{for every }p\in\mathcal P_\theta,\qquad \sigma(1+x_i)=\sigma(1-x_i)=1\quad(1\leq i\leq d).
\]
The box inequalities satisfy
\[
1+x_i>0,\ 1-x_i>0\quad(1\leq i\leq d)\quad\Longleftrightarrow\quad x\in D.
\]
Consequently,
\[
\begin{aligned}
D\setminus\mathcal S_{\theta,\Lambda}
&=\left\{x\in D:p_{\theta,jk,c}(x)\neq0\ \text{for every }(j,k,c)\in\mathcal I_{\theta,\Lambda}\right\}\\
&=\bigsqcup_{\sigma\in\mathscr S_\theta}V_{\theta,\sigma}.
\end{aligned}
\]

Each set \(V_{\theta,\sigma}\) in this union is open. Since the union is finite, each is also closed relative to \(D\setminus\mathcal S_{\theta,\Lambda}\). Its connected components are therefore exactly the input regions it contains. Hence
\[
R_{\theta,\Lambda}=\sum_{\sigma\in\mathscr S_\theta}b_0(V_{\theta,\sigma})\leq\sum_{\sigma\in\{-1,0,1\}^{\mathcal P_\theta}}b_0(V_{\theta,\sigma}).
\]

By the polynomial sign-condition bound \citep[Theorem~5.1]{basu2009asymptotically}, there exists a constant \(A_{d,q}>0\), depending only on \(d\) and \(q\), such that
\[
\sum_{\sigma\in\{-1,0,1\}^{\mathcal P_\theta}}b_0(V_{\theta,\sigma})\leq A_{d,q}m_\theta^d.
\]
Since \(N\geq2\) and \(0\in\Lambda\),
\[
K=|\Lambda|\binom N2\geq1,\qquad K+2d\leq K+2dK=(1+2d)K.
\]
It follows that
\[
\begin{aligned}
R_{\theta,\Lambda}
&\leq A_{d,q}m_\theta^d\\
&\leq A_{d,q}(K+2d)^d\\
&\leq A_{d,q}(1+2d)^dK^d.
\end{aligned}
\]
Set \(C_{d,q}:=A_{d,q}(1+2d)^d\). This constant is independent of \(\theta\), so
\[
\mathcal C_\Lambda(\mathcal F;D)=\sup_{\theta\in\Theta}R_{\theta,\Lambda}\leq C_{d,q}K^d.
\]
This completes the proof.
\end{proof}

\section{Proof of the Softmax Attention Upper Bound}
\label{app:single-head-upper}

Throughout the upper, lower, and tight bound proofs for softmax attention, fix integers \(N\geq2\), \(d\geq1\), \(M\geq0\), and \(1\leq r\leq\min\{d,N-1\}\). Let \(D\subseteq\mathbb R^d\) be nonempty, open, and convex, and fix \(\tau,\delta>0\). The query is affine, and the keys are freely chosen and independent of the input. The query and key dimension \(d_k\) is a fixed integer satisfying \(d_k\geq r+1\). All coefficients are unrestricted in magnitude. Let \(\mathrm e\) denote the base of the natural logarithm and write
\[
m:=N-1,\qquad \Lambda:=\Lambda_{\delta,M},\qquad K_{\mathrm A}:=(2M+1)\binom N2.
\]
An admissible coefficient parameter \(\theta\) specifies \(a_{\theta,j}\in\mathbb R^d\) and \(b_{\theta,j}\in\mathbb R\), for \(1\leq j\leq N\), with
\[
s_{\theta,j}(x):=a_{\theta,j}^{\top}x+b_{\theta,j},\qquad r_\theta:=\dim\operatorname{span}\{a_{\theta,j}-a_{\theta,N}:1\leq j<N\}\leq r.
\]
These parameters specify the weight maps in \(\mathcal T^{\mathrm{aff}}_{N,r}\). Let \(R_\theta:=R_{\theta,\Lambda}\) be the region count for a fixed \(\theta\) as defined in Section~\ref{sec:log-ratio-counting}. Write
\[
\mathcal C_{\mathrm A}:=\mathcal C_{\delta,M}(\mathcal T^{\mathrm{aff}}_{N,r};D)=\sup_{\theta:r_\theta\leq r}R_\theta.
\]

\begin{proof}[Proof of Theorem~\ref{thm:single-head-upper}]
Fix an admissible \(\theta\). The score-difference map \(\Phi_\theta\) is affine with linear part given by the rows \((a_{\theta,j}-a_{\theta,N})^\top/\tau\) for \(1\leq j<N\). Since \(D\) is nonempty and open, \(\operatorname{aff}(D)=\mathbb R^d\). Hence
\[
\dim\operatorname{aff}(\Phi_\theta(D))=\dim\operatorname{span}\{(a_{\theta,j}-a_{\theta,N})/\tau:1\leq j<N\}=r_\theta.
\]
Each target chamber \(Q\) is convex. Since \(D\) is convex and \(\Phi_\theta\) is affine, \(\Phi_\theta^{-1}(Q)\) is convex and thus connected whenever nonempty. Proposition~\ref{prop:geometric-counting} applies with \(B_\theta=1\) and gives
\[
R_\theta\leq\sum_{i=0}^{r_\theta}\binom{K_{\mathrm A}}i\leq\sum_{i=0}^{r}\binom{K_{\mathrm A}}i.
\]
Taking the supremum over admissible \(\theta\) yields
\[
\mathcal C_{\mathrm A}\leq\sum_{i=0}^{r}\binom{K_{\mathrm A}}i.
\]
Since
\[
K_{\mathrm A}\geq\binom N2=\frac{N(N-1)}2\geq N-1\geq r,
\]
the number \(t:=r/K_{\mathrm A}\) belongs to \((0,1]\). For \(0\leq i\leq r\), we have \(t^r\leq t^i\). The binomial theorem and \(1+t\leq\exp(t)\) imply
\[
\begin{aligned}
t^r\sum_{i=0}^{r}\binom{K_{\mathrm A}}i
&\leq\sum_{i=0}^{r}\binom{K_{\mathrm A}}it^i\leq\sum_{i=0}^{K_{\mathrm A}}\binom{K_{\mathrm A}}it^i\\
&=(1+t)^{K_{\mathrm A}}\leq\exp(K_{\mathrm A}t)=\mathrm e^r.
\end{aligned}
\]
Dividing by \(t^r>0\) gives
\[
\mathcal C_{\mathrm A}\leq\sum_{i=0}^{r}\binom{K_{\mathrm A}}i\leq\frac{\mathrm e^r}{t^r}=\mathrm e^r\left(\frac{K_{\mathrm A}}r\right)^r=\left(\frac{\mathrm e K_{\mathrm A}}r\right)^r.
\]
This completes the proof.
\end{proof}

\section{Proof of the Softmax Attention Lower Bound}
\label{app:single-head-lower}

We retain the notation of Appendix~\ref{app:single-head-upper}. To prove the lower bound, we construct an affine score-difference map whose image meets sufficiently many comparison chambers. We first show that a single attention head can realize all the required score differences simultaneously.

Define \(\mathsf A_\theta\in\mathbb R^{m\times d}\), \(v_\theta\in\mathbb R^m\), and the normalized score-difference map \(F_\theta:D\to\mathbb R^m\) by
\[
(\mathsf A_\theta)_{j,:}:=\frac{(a_{\theta,j}-a_{\theta,N})^\top}{\tau\delta},\qquad (v_\theta)_j:=\frac{b_{\theta,j}-b_{\theta,N}}{\tau\delta},\qquad 1\leq j\leq m,
\]
\[
F_\theta(x):=\mathsf A_\theta x+v_\theta=\delta^{-1}\Phi_\theta(x),\qquad \operatorname{rank}\mathsf A_\theta=r_\theta.
\]
Here \((\mathsf A_\theta)_{j,:}\) denotes the \(j\)-th row of \(\mathsf A_\theta\). We use the convention \((F_\theta(x))_N:=0\) for the reference key.

\begin{lemma}[Affine-score realization]
\label{lem:attention-affine-realization}
For every admissible \(\theta\), there exist an affine query \(\widetilde q_\theta:D\to\mathbb R^{d_k}\) and fixed keys \(\widetilde k_{\theta,1},\ldots,\widetilde k_{\theta,N}\in\mathbb R^{d_k}\) such that
\[
\frac{\widetilde q_\theta(x)^\top\widetilde k_{\theta,j}}{\sqrt{d_k}}=s_{\theta,j}(x)-s_{\theta,N}(x),\qquad x\in D,\quad 1\leq j\leq N.
\]
Consequently, the head realizes the normalized weight map specified by \(\theta\).
\end{lemma}

\begin{proof}[Proof of Lemma~\ref{lem:attention-affine-realization}]
Fix an admissible \(\theta\). Since \(\operatorname{rank}\mathsf A_\theta=r_\theta\leq r\leq d\), extend a basis of its row space to \(r\) linearly independent rows in \(\mathbb R^d\). Let \(\mathsf L_\theta\in\mathbb R^{r\times d}\) have these rows. Expressing each row of \(\mathsf A_\theta\) in this basis gives a matrix \(\mathsf T_\theta\in\mathbb R^{m\times r}\) such that
\[
\mathsf A_\theta=\mathsf T_\theta\mathsf L_\theta.
\]
Since \(d_k\geq r+1\), choose \(J\in\mathbb R^{d_k\times(r+1)}\) with \(J^\top J=I_{r+1}\), where \(I_{r+1}\) is the identity matrix of order \(r+1\). Define
\[
\widetilde q_\theta(x):=J\begin{pmatrix}\mathsf L_\theta x\\1\end{pmatrix},\qquad \widetilde k_{\theta,N}:=0\in\mathbb R^{d_k},
\]
\[
\widetilde k_{\theta,j}:=\sqrt{d_k}\,\tau\delta\,J\begin{pmatrix}(\mathsf T_\theta)_{j,:}^\top\\(v_\theta)_j\end{pmatrix},\qquad 1\leq j\leq m.
\]
The query is affine and the keys are independent of \(x\). For \(1\leq j\leq m\),
\[
\begin{aligned}
\frac{\widetilde q_\theta(x)^\top\widetilde k_{\theta,j}}{\sqrt{d_k}}
&=\tau\delta\begin{pmatrix}\mathsf L_\theta x\\1\end{pmatrix}^{\!\top}J^\top J\begin{pmatrix}(\mathsf T_\theta)_{j,:}^\top\\(v_\theta)_j\end{pmatrix}\\
&=\tau\delta\bigl((\mathsf T_\theta)_{j,:}\mathsf L_\theta x+(v_\theta)_j\bigr)\\
&=\tau\delta\bigl((\mathsf A_\theta)_{j,:}x+(v_\theta)_j\bigr)\\
&=\tau\delta(F_\theta(x))_j=s_{\theta,j}(x)-s_{\theta,N}(x).
\end{aligned}
\]
For \(j=N\), both sides vanish. The common shift \(-s_{\theta,N}(x)\) preserves all normalized weights.
\end{proof}

We next describe the comparison arrangement in the coordinates of \(F_\theta\). Dividing the log-ratios by \(\delta\) converts the comparison levels to the integers from \(-M\) to \(M\). Define
\[
\mathcal I:=\{(j,k,\nu):1\leq j<k\leq N,\ \nu\in\mathbb Z,\ -M\leq\nu\leq M\}.
\]
For \(\alpha=(j,k,\nu)\in\mathcal I\), put
\begin{equation}
\label{eq:attention-normalized-comparison}
g_{\theta,\alpha}(x):=(F_\theta(x))_j-(F_\theta(x))_k-\nu=\frac{\ell_{\theta,jk}(x)-\nu\delta}{\delta}.
\end{equation}
Thus \(|\mathcal I|=K_{\mathrm A}\). Let \(\mathcal I_\theta:=\{\alpha\in\mathcal I:g_{\theta,\alpha}\not\equiv0\text{ on }D\}\). The boundary union and region count are
\[
\mathcal S_\theta:=\bigcup_{\alpha\in\mathcal I_\theta}\{x\in D:g_{\theta,\alpha}(x)=0\},\qquad R_\theta=b_0(D\setminus\mathcal S_\theta).
\]

For \(y=(y_1,\ldots,y_m)\in\mathbb R^m\), set \(y_N:=0\). The corresponding arrangement is
\[
\mathscr B_{N,M}:=\bigl\{\{y\in\mathbb R^m:y_j-y_k=\nu\}:1\leq j<k\leq N,\ \nu\in\mathbb Z,\ -M\leq\nu\leq M\bigr\}.
\]
For \(1\leq j\leq m\), put \(\beta_j:=MN+j\). Define \(\gamma_i\), \(0\leq i\leq m\), by
\[
\prod_{j=1}^{m}(1+\beta_j z)=\sum_{i=0}^{m}\gamma_i z^i,
\]
where \(z\) is a formal variable. These are the elementary symmetric coefficients of \(\beta_1,\ldots,\beta_m\), so \(\gamma_i>0\), \(\gamma_0=1\), and
\[
\gamma_1=\sum_{j=1}^{m}\beta_j=mMN+\frac{m(m+1)}2=(2M+1)\frac{N(N-1)}2=K_{\mathrm A}.
\]

An intersection flat is a nonempty intersection of arrangement hyperplanes, including the ambient space as the empty intersection. For a flat \(X\) of \(\mathscr B_{N,M}\), let \(c_X:=m-\dim X\). An affine \(r\)-plane \(P\subseteq\mathbb R^m\) is generic if, for every intersection flat \(X\) of \(\mathscr B_{N,M}\), \(P\cap X\) is nonempty of dimension \(r-c_X\) when \(c_X\leq r\), and empty when \(c_X>r\). Write \(\mathscr B_{N,M}|P\) for the arrangement of nonempty proper hyperplane intersections with \(P\). For a finite hyperplane arrangement \(\mathcal A\) in an affine space \(W\), we define its characteristic polynomial by
\[
\chi_{\mathcal A}(z):=\sum_{\substack{\mathcal B\subseteq\mathcal A\\ \bigcap\mathcal B\ne\varnothing}}(-1)^{|\mathcal B|}z^{\dim(\bigcap\mathcal B)},
\]
where the intersection of the empty subfamily is \(W\).

\begin{lemma}[Classical generic-section count]
\label{lem:attention-generic-section}
The pairs \((T,v)\in\mathbb R^{m\times r}\times\mathbb R^m\) for which \(\operatorname{rank}T=r\) and \(P=v+\operatorname{im}T\) is generic form a dense open subset. For every such generic \(P\), the characteristic polynomials satisfy
\[
\chi_{\mathscr B_{N,M}}(z)=\prod_{j=1}^{m}(z-\beta_j)=\sum_{i=0}^{m}(-1)^i\gamma_i z^{m-i},
\]
\[
\chi_{\mathscr B_{N,M}|P}(z)=\sum_{i=0}^{r}(-1)^i\gamma_i z^{r-i}.
\]
Consequently, the number of chambers of the section is
\[
G_{N,M,r}:=\left|\pi_0\!\left(P\setminus\bigcup_{H\in\mathscr B_{N,M}}H\right)\right|=\sum_{i=0}^{r}\gamma_i.
\]
\end{lemma}

\begin{proof}[Proof of Lemma~\ref{lem:attention-generic-section}]
Let \(\mathcal L\) be the finite set of proper intersection flats of \(\mathscr B_{N,M}\). For each \(X\in\mathcal L\), choose \(c_X\) defining hyperplanes with linearly independent normals, and write
\[
X=\{y\in\mathbb R^m:C_Xy=b_X\},\qquad C_X\in\mathbb R^{c_X\times m},\qquad b_X\in\mathbb R^{c_X},\qquad \operatorname{rank}C_X=c_X.
\]
For a matrix \(T\) of rank \(r\), the intersection with \(P=v+\operatorname{im}T\) is parameterized by
\[
P\cap X=\{v+Tu:u\in\mathbb R^r,\ C_XTu=b_X-C_Xv\}.
\]
Since \(u\mapsto v+Tu\) is injective, consistency of this system implies
\[
\dim(P\cap X)=r-\operatorname{rank}(C_XT).
\]
Consequently, the conditions
\begin{equation}
\label{eq:generic-section-rank-conditions}
\operatorname{rank}T=r,\qquad \begin{cases}\operatorname{rank}(C_XT)=c_X,&c_X\leq r,\\ \operatorname{rank}[C_XT\mid b_X-C_Xv]=r+1,&c_X>r,\end{cases}\qquad X\in\mathcal L
\end{equation}
imply genericity. When \(c_X\leq r\), the system is surjective and its solution space has dimension \(r-c_X\). When \(c_X>r\), the augmented matrix has larger rank than the coefficient matrix, so the system is inconsistent.

Conversely, suppose \(\operatorname{rank}T=r\) and \(P\) is generic. If \(c_X\leq r\), the dimension formula gives \(\operatorname{rank}(C_XT)=c_X\). If \(c_X>r\), let \(Y\) be the intersection of the first \(r\) hyperplanes chosen to define \(X\), and let \(C_Y\) consist of the corresponding rows of \(C_X\). These hyperplanes have independent normals, so \(Y\) is an intersection flat of codimension \(r\) containing \(X\). Genericity gives a nonempty zero-dimensional intersection \(P\cap Y\), and hence
\[
r=\operatorname{rank}(C_YT)\leq\operatorname{rank}(C_XT)\leq r.
\]
Because \(P\cap X=\varnothing\), its defining system is inconsistent. Therefore,
\[
r=\operatorname{rank}(C_XT)<\operatorname{rank}[C_XT\mid b_X-C_Xv]\leq r+1.
\]
Thus Eq.~\eqref{eq:generic-section-rank-conditions} characterizes exactly the parameter pairs in the statement.

Each maximal-rank condition in Eq.~\eqref{eq:generic-section-rank-conditions} is equivalent to the nonvanishing of the sum of squares of the corresponding maximal minors. These sums are nonzero polynomials in the entries of \(T\) and \(v\). For \(T\), this follows from \(m\geq r\). For each \(X\), surjectivity of \(C_X\) allows \(C_XT\) to have rank \(c_X\) when \(c_X\leq r\), and allows the \(r\) columns of \(C_XT\), together with \(b_X-C_Xv\), to be linearly independent when \(c_X>r\). Their finite product is therefore a nonzero polynomial. Its nonvanishing set is open and dense, proving the first assertion.

For the characteristic polynomial, define
\[
V:=\{u=(u_1,\ldots,u_N)\in\mathbb R^N:\textstyle\sum_{j=1}^{N}u_j=0\}.
\]
The map \(u\mapsto(u_1-u_N,\ldots,u_m-u_N)\) is a linear isomorphism from \(V\) to \(\mathbb R^m\) that preserves coordinate differences. Under this isomorphism, \(\mathscr B_{N,M}\) corresponds to the hyperplanes \(u_j-u_k=\nu\) in \(V\), where \(1\leq j<k\leq N\) and \(\nu\) ranges over the integers from \(-M\) to \(M\). These hyperplanes form the type \(A_{N-1}\) extended Catalan arrangement. When \(M=0\), only the hyperplanes \(u_j=u_k\) remain, giving the Coxeter arrangement of the same type. The characteristic-polynomial formula \citep[Theorems~1.1 and~1.2]{athanasiadis2004generalized} gives
\[
\chi_{\mathscr B_{N,M}}(z)=\prod_{j=1}^{m}(z-MN-j)=\prod_{j=1}^{m}(z-\beta_j)=\sum_{i=0}^{m}(-1)^i\gamma_i z^{m-i}.
\]

For a hyperplane arrangement \(\mathcal A\) in a \(k\)-dimensional affine space, we use the combinatorial Poincar\'e polynomial \(p_{\mathcal A}(z):=(-z)^k\chi_{\mathcal A}(-z^{-1})\). The ambient dimension is \(m\) for \(\mathscr B_{N,M}\) and \(r\) for \(\mathscr B_{N,M}|P\). Thus
\[
p_{\mathscr B_{N,M}}(z)=(-z)^m\chi_{\mathscr B_{N,M}}(-z^{-1})=\sum_{i=0}^{m}\gamma_i z^i.
\]
The generic-section truncation theorem is stated for complex arrangements \citep[Proposition~2.3.1]{yoshinaga2007hyperplane}. Interpreting the real equations defining \(\mathscr B_{N,M}\) and \(P\) over \(\mathbb C\) preserves the ranks of the coefficient and augmented matrices. Thus the same intersections are nonempty and their dimensions are unchanged. The resulting complex \(r\)-plane is therefore generic, and the combinatorial Poincar\'e polynomials of the arrangement and its section are unchanged. The theorem gives
\[
p_{\mathscr B_{N,M}|P}(z)=\sum_{i=0}^{r}\gamma_i z^i.
\]
Converting back to the characteristic polynomial yields
\[
\chi_{\mathscr B_{N,M}|P}(z)=z^r p_{\mathscr B_{N,M}|P}(-z^{-1})=z^r\sum_{i=0}^{r}\gamma_i(-z^{-1})^i=\sum_{i=0}^{r}(-1)^i\gamma_i z^{r-i}.
\]
Finally, the region formula \citep[Theorem~2.2.1]{yoshinaga2007hyperplane} gives
\[
\begin{aligned}
G_{N,M,r}&=(-1)^r\chi_{\mathscr B_{N,M}|P}(-1)\\
&=(-1)^r\sum_{i=0}^{r}(-1)^i\gamma_i(-1)^{r-i}\\
&=\sum_{i=0}^{r}\gamma_i.
\end{aligned}
\]
\end{proof}

\begin{proof}[Proof of Theorem~\ref{thm:single-head-lower}]
Choose \((T,v)\) as in Lemma~\ref{lem:attention-generic-section}, and define the affine isomorphism \(\psi:\mathbb R^r\to P\) by \(\psi(u):=v+Tu\). Let
\[
\mathscr C:=\pi_0\!\left(\mathbb R^r\setminus\bigcup_{H\in\mathscr B_{N,M}}\psi^{-1}(H)\right).
\]
The lemma gives \(|\mathscr C|=G_{N,M,r}\). Choose one point \(u_C\in C\) for each \(C\in\mathscr C\).

Let \(\|\cdot\|\) denote the Euclidean norm. Since \(D\) is nonempty and open, choose \(x_0\in D\) and \(\varepsilon>0\) such that
\[
B(x_0,\varepsilon):=\{x\in\mathbb R^d:\|x-x_0\|<\varepsilon\}\subseteq D.
\]
Choose \(U\in\mathbb R^{d\times r}\) with \(U^\top U=I_r\), where \(I_r\) is the \(r\)-dimensional identity matrix, and choose a finite number
\[
\lambda>\varepsilon^{-1}\max_{C\in\mathscr C}\|u_C\|.
\]
Define
\[
F_*(x):=v+\lambda TU^\top(x-x_0),\qquad s_j^*(x):=\tau\delta(F_*)_j(x)\ (1\leq j\leq m),\qquad s_N^*(x):=0.
\]
Let \(\theta_*\) denote the resulting affine coefficient parameter. Its normalized score-difference matrix is \(\mathsf A_{\theta_*}=\lambda TU^\top\). Since \(U^\top U=I_r\),
\[
r=\operatorname{rank}T=\operatorname{rank}\bigl((TU^\top)U\bigr)\leq\operatorname{rank}(TU^\top)\leq\operatorname{rank}T=r.
\]
Thus \(r_{\theta_*}=\operatorname{rank}\mathsf A_{\theta_*}=r\). Since \(s_N^*\equiv0\), Lemma~\ref{lem:attention-affine-realization} realizes all the scores \(s_1^*,\ldots,s_N^*\) exactly with one affine query and \(N\) fixed keys.

For each \(C\in\mathscr C\), put \(x_C:=x_0+\lambda^{-1}Uu_C\). Then
\[
\|x_C-x_0\|=\lambda^{-1}\sqrt{u_C^\top U^\top Uu_C}=\lambda^{-1}\|u_C\|<\varepsilon,
\]
and
\[
F_*(x_C)=v+\lambda TU^\top(\lambda^{-1}Uu_C)=v+Tu_C=\psi(u_C).
\]
Thus \(x_C\in D\) and \(F_*(x_C)=\psi(u_C)\) avoids every hyperplane in \(\mathscr B_{N,M}\). Distinct chambers \(C,C'\in\mathscr C\) have different strict sign vectors, since each nonempty strict sign realization of affine comparisons is convex. By Eq.~\eqref{eq:attention-normalized-comparison}, some \(g_{\theta_*,\alpha}\) takes opposite signs at \(x_C\) and \(x_{C'}\). Its continuity places these points in distinct input regions. Counting the selected points gives
\begin{equation}
\label{eq:attention-attained-generic-count}
\mathcal C_{\mathrm A}\geq R_{\theta_*}\geq|\mathscr C|=G_{N,M,r}=\sum_{i=0}^{r}\gamma_i.
\end{equation}

For \(1\leq j\leq m\),
\[
\beta_j-\frac jm\beta_m=(MN+j)-\frac jm(MN+m)=MN\left(1-\frac jm\right)\geq0.
\]
Multiplying these inequalities yields
\[
\prod_{j=1}^{m}\beta_j\geq\prod_{j=1}^{m}\left(\frac jm\beta_m\right)=\left(\frac{\beta_m}{m}\right)^m m!.
\]
For \(0\leq i\leq r-1\), the denominators \(r-i\) are positive and
\[
r(m-i)-m(r-i)=i(m-r)\geq0,\qquad \frac{m-i}{r-i}\geq\frac mr.
\]
Consequently,
\[
\binom mr=\prod_{i=0}^{r-1}\frac{m-i}{r-i}\geq\prod_{i=0}^{r-1}\frac mr=(m/r)^r.
\]
Since \(0<\beta_j\leq\beta_m\) for \(1\leq j\leq m\), we have \(K_{\mathrm A}=\sum_{j=1}^{m}\beta_j\leq m\beta_m\). Maclaurin's inequality \citep{hardy1952inequalities} and the factorial bound \citep{robbins1955remark} give
\[
\left(\frac{\gamma_r}{\binom mr}\right)^{1/r}\geq\gamma_m^{1/m}=\left(\prod_{j=1}^{m}\beta_j\right)^{1/m},\qquad m!\geq\left(\frac m{\mathrm e}\right)^m.
\]
Combining these estimates yields
\[
\begin{aligned}
\gamma_r&\geq\binom mr\left(\prod_{j=1}^{m}\beta_j\right)^{r/m}\\
&\geq\binom mr\left(\frac{\beta_m}{m}\right)^r(m!)^{r/m}\\
&\geq\left(\frac mr\right)^r\left(\frac{\beta_m}{m}\right)^r\left(\frac m{\mathrm e}\right)^r\\
&=\left(\frac{m\beta_m}{\mathrm e r}\right)^r\geq\left(\frac{K_{\mathrm A}}{\mathrm e r}\right)^r.
\end{aligned}
\]
Finally, Eq.~\eqref{eq:attention-attained-generic-count} implies
\[
\mathcal C_{\mathrm A}\geq R_{\theta_*}\geq\sum_{i=0}^{r}\gamma_i\geq\gamma_r\geq\left(\frac{K_{\mathrm A}}{\mathrm e r}\right)^r.
\]
This completes the proof.
\end{proof}

\section{Proof of the Tight Softmax Attention Bounds}
\label{app:single-head-tight}
\label{app:single-head-bounds}

Retain the assumptions and notation fixed in Appendix~\ref{app:single-head-upper}. In particular, \(\mathcal C_{\mathrm A}\) is the maximum over the same attention family, input domain, and comparison levels.

\begin{proof}[Proof of Corollary~\ref{cor:single-head-tight}]
Theorems~\ref{thm:single-head-upper} and~\ref{thm:single-head-lower} give
\[
(\mathrm e r)^{-r}K_{\mathrm A}^{r}=\left(\frac{K_{\mathrm A}}{\mathrm e r}\right)^r\leq\mathcal C_{\mathrm A}\leq\left(\frac{\mathrm e K_{\mathrm A}}r\right)^r=\left(\frac{\mathrm e}r\right)^rK_{\mathrm A}^{r}.
\]
For fixed \(r\), both coefficients depend only on \(r\), proving \(\mathcal C_{\mathrm A}=\Theta_r(K_{\mathrm A}^{r})\). Furthermore,
\[
M+1\leq2M+1\leq2(M+1),\qquad \frac N2\leq N-1\leq N.
\]
Consequently,
\[
K_{\mathrm A}=(2M+1)\frac{N(N-1)}2\geq(M+1)\frac{N(N/2)}2=\frac14(M+1)N^2,
\]
\[
K_{\mathrm A}=(2M+1)\frac{N(N-1)}2\leq2(M+1)\frac{N\cdot N}2=(M+1)N^2.
\]
Raising to the positive integer power \(r\) yields
\[
4^{-r}(M+1)^rN^{2r}\leq K_{\mathrm A}^{r}\leq(M+1)^rN^{2r}.
\]
Substitution gives
\[
(4\mathrm e r)^{-r}(M+1)^rN^{2r}\leq\mathcal C_{\mathrm A}\leq\left(\frac{\mathrm e}r\right)^r(M+1)^rN^{2r}.
\]
The two constants depend only on \(r\), uniformly over the stated domains and parameters. Hence
\[
\mathcal C_{\delta,M}(\mathcal T^{\mathrm{aff}}_{N,r};D)=\Theta_r(K_{\mathrm A}^{r})=\Theta_r\!\left((M+1)^rN^{2r}\right).
\]
This completes the proof.
\end{proof}

\section{Proof of the tight Expressivity Bound for MoE Gate}
\label{app:moe-gating}

\begin{proof}[Proof of Corollary~\ref{cor:moe-gating-tight}]
Retain the nonempty open convex domain \(D\subseteq\mathbb R^d\), expert count \(E\geq2\), rank bound \(1\leq r_{\mathrm g}\leq\min\{d,E-1\}\), and temperature \(\tau>0\) from the corollary. Let \(\Lambda:=\Lambda_{\delta,M}\), where \(\delta>0\) is the comparison spacing and \(M\geq0\) is an integer.

For an admissible gate parameter choice \(\vartheta=((\alpha_e,\beta_e))_{e=1}^{E}\), with \(\alpha_e\in\mathbb R^d\) and \(\beta_e\in\mathbb R\), define the affine coefficient parameter \(\theta\) by \(a_{\theta,e}:=\alpha_e\) and \(b_{\theta,e}:=\beta_e\). Their score-difference dimension satisfies
\[
\dim\operatorname{span}\{a_{\theta,e}-a_{\theta,E}:1\leq e<E\}=\dim\operatorname{span}\{\alpha_e-\alpha_E:1\leq e<E\}=\rho_\vartheta\leq r_{\mathrm g}.
\]
Thus these coefficients define a member of \(\mathcal T^{\mathrm{aff}}_{E,r_{\mathrm g}}\). For every \(x\in D\) and \(e\in\{1,\ldots,E\}\),
\[
w_{\theta,e}^{(\tau)}(x)=\frac{\exp((a_{\theta,e}^{\top}x+b_{\theta,e})/\tau)}{\sum_{u=1}^{E}\exp((a_{\theta,u}^{\top}x+b_{\theta,u})/\tau)}=\frac{\exp((\alpha_e^{\top}x+\beta_e)/\tau)}{\sum_{u=1}^{E}\exp((\alpha_u^{\top}x+\beta_u)/\tau)}=g_{\vartheta,e}^{(\tau)}(x).
\]
Every pairwise comparison level set consequently agrees for the two maps. Comparisons identically equal to a level are also identical, so the retained boundary unions and their complementary connected components agree.

Conversely, every admissible coefficient choice in \(\mathcal T^{\mathrm{aff}}_{E,r_{\mathrm g}}\) defines a gate by setting \(\alpha_e:=a_{\theta,e}\) and \(\beta_e:=b_{\theta,e}\). The same identities preserve the rank constraint and normalized weights. Hence the two weight-map families coincide, giving
\[
\mathcal C_{\delta,M}(\mathcal M^{\mathrm{gate}}_{E,r_{\mathrm g}};D)=\mathcal C_{\delta,M}(\mathcal T^{\mathrm{aff}}_{E,r_{\mathrm g}};D).
\]
Theorems~\ref{thm:single-head-upper} and~\ref{thm:single-head-lower}, with \(N=E\) and \(r=r_{\mathrm g}\), give the claimed inequalities. Corollary~\ref{cor:single-head-tight} gives the asymptotic order.
\end{proof}

\section{Proof of the tight Expressivity Bound for Gaussian Posterior}
\label{app:gaussian-posterior}

\begin{proof}[Proof of Theorem~\ref{thm:gaussian-posterior-tight}]
Fix integers \(d\geq1\), \(n\geq2\), and \(M\geq0\), and real numbers \(\delta,\tau>0\). Set
\[
D:=(-1,1)^d,\qquad \Lambda:=\Lambda_{\delta,M},
\]
\[
K_{\mathrm G}:=(2M+1)\binom n2\geq1,\qquad r_{\mathrm G}:=\min\{d,n-1\}.
\]
Use the Gaussian posterior family \(\mathcal G_{n,d}\) defined in Section~\ref{sec:gaussian-posterior}. Its scores \(s^{\mathrm G}_{\xi,j}=\tau\log(\pi_j\varphi_{\xi,j})\) have total degree at most two, as established there. By \citet[Theorem~5.1]{basu2009asymptotically}, choose an integer \(B_d\geq1\), depending only on \(d\), that bounds the number of connected components of every subset of \(\mathbb R^d\) defined by at most \(d(d+1)\) strict polynomial inequalities of degree at most two.

If \(n\geq d+1\), then \(r_{\mathrm G}=d\). Proposition~\ref{prop:algebraic-comparison-bound}, with \(q=2\), gives
\[
\mathcal C_{\delta,M}(\mathcal G_{n,d};D)\leq C_{d,2}K_{\mathrm G}^{d}=C_{d,2}K_{\mathrm G}^{r_{\mathrm G}},
\]
where \(C_{d,2}\) is the constant in that proposition and depends only on \(d\).

Suppose now that \(2\leq n\leq d\), so \(r_{\mathrm G}=n-1\). Fix admissible Gaussian parameters \(\xi\), and let \(\Phi_\xi:D\to\mathbb R^{n-1}\) and \(\mathscr Q_{\xi,\Lambda}\) be the reference score-difference map and target chamber set from Section~\ref{sec:log-ratio-counting}. For \(1\leq j<k\leq n\), define
\[
\ell_{\xi,jk}(x):=\log\frac{p_{\xi,j}(x)}{p_{\xi,k}(x)},\qquad \Lambda_{\xi,jk}^{\mathrm{act}}:=\{c\in\Lambda:\ell_{\xi,jk}\not\equiv c\text{ on }D\}.
\]
For a chamber \(Q\in\mathscr Q_{\xi,\Lambda}\), choose \(y^Q\in Q\). Use the reference convention \(y_n:=0\) for \(y\in\mathbb R^{n-1}\), including \(y_n^Q=0\), and set
\[
\lambda^-_{Q,jk}:=\max\!\left(\{c\in\Lambda_{\xi,jk}^{\mathrm{act}}:c<y_j^Q-y_k^Q\}\cup\{-\infty\}\right),
\]
\[
\lambda^+_{Q,jk}:=\min\!\left(\{c\in\Lambda_{\xi,jk}^{\mathrm{act}}:c>y_j^Q-y_k^Q\}\cup\{+\infty\}\right).
\]
The chamber description by strict hyperplane signs \citep[Section~1.1]{stanley2007introduction} yields
\[
Q=\bigcap_{1\leq j<k\leq n}\{y\in\mathbb R^{n-1}:\lambda^-_{Q,jk}<y_j-y_k<\lambda^+_{Q,jk}\}.
\]
Write \(\Phi_{\xi,j}\) for the \(j\)-th coordinate of \(\Phi_\xi\) when \(j<n\), and set \(\Phi_{\xi,n}:=0\). The reference log-ratio identity \(\Phi_{\xi,j}(x)-\Phi_{\xi,k}(x)=\ell_{\xi,jk}(x)\) gives the entire inverse image:
\[
\Phi_\xi^{-1}(Q)=\{x\in D:\lambda^-_{Q,jk}<\ell_{\xi,jk}(x)<\lambda^+_{Q,jk}\text{ for all }1\leq j<k\leq n\}.
\]
Each finite endpoint gives one strict polynomial inequality of degree at most two; infinite endpoints impose no condition. Together with \(1+x_i>0\) and \(1-x_i>0\), for \(1\leq i\leq d\), this describes the inverse image using at most
\[
2\binom n2+2d=n(n-1)+2d\leq d(d-1)+2d=d(d+1)
\]
strict polynomial inequalities of degree at most two. Hence
\[
b_0\!\left(\Phi_\xi^{-1}(Q)\right)\leq B_d\qquad\text{for every }Q\in\mathscr Q_{\xi,\Lambda}.
\]

Define \(r_\xi:=\dim\operatorname{aff}(\Phi_\xi(D))\leq n-1\). Since \(K_{\mathrm G}\geq1\), for \(0\leq i\leq n-1\),
\[
\binom{K_{\mathrm G}}i\leq K_{\mathrm G}^{i}\leq K_{\mathrm G}^{n-1}.
\]
Proposition~\ref{prop:geometric-counting} therefore gives
\[
\begin{aligned}R_{\xi,\Lambda}&\leq B_d\sum_{i=0}^{r_\xi}\binom{K_{\mathrm G}}i\leq B_d\sum_{i=0}^{n-1}\binom{K_{\mathrm G}}i\\&\leq B_d\sum_{i=0}^{n-1}K_{\mathrm G}^{n-1}=B_d nK_{\mathrm G}^{n-1}\leq dB_dK_{\mathrm G}^{r_{\mathrm G}}.\end{aligned}
\]
Taking the supremum over \(\xi\) and setting \(A_d:=\max\{C_{d,2},dB_d\}\) proves, in both cases,
\[
\mathcal C_{\delta,M}(\mathcal G_{n,d};D)\leq A_dK_{\mathrm G}^{r_{\mathrm G}}.
\]

For the lower bound, Theorem~\ref{thm:single-head-lower}, with \(N=n\) and \(r=r_{\mathrm G}\), supplies affine coefficients \(a_j\in\mathbb R^d\), \(b_j\in\mathbb R\), and a parameter choice \(\theta:=((a_j,b_j))_{j=1}^{n}\) satisfying
\[
R_{\theta,\Lambda}\geq\left(\frac{K_{\mathrm G}}{\mathrm e r_{\mathrm G}}\right)^{r_{\mathrm G}}.
\]
Let \(I_d\) be the \(d\)-dimensional identity matrix and \(\|\cdot\|\) the Euclidean norm. Define
\[
Z_*:=\sum_{u=1}^{n}\exp\!\left(\frac{b_u}{\tau}+\frac{\|a_u\|^2}{2\tau^2}\right)>0,
\]
and choose Gaussian parameters
\[
\Sigma_j:=I_d,\qquad \mu_j:=\frac{a_j}{\tau},\qquad \pi_j:=\frac{\exp\!\left(b_j/\tau+\|a_j\|^2/(2\tau^2)\right)}{Z_*},\qquad 1\leq j\leq n.
\]
Every \(\Sigma_j\) is positive definite, and
\[
\pi_j>0,\qquad \sum_{j=1}^{n}\pi_j=\frac{\sum_{j=1}^{n}\exp\!\left(b_j/\tau+\|a_j\|^2/(2\tau^2)\right)}{Z_*}=\frac{Z_*}{Z_*}=1.
\]
For each \(x\in D\),
\[
\begin{aligned}\|x-a_j/\tau\|^2&=(x-a_j/\tau)^\top(x-a_j/\tau)\\&=x^\top x-\frac{x^\top a_j}{\tau}-\frac{a_j^\top x}{\tau}+\frac{a_j^\top a_j}{\tau^2}\\&=\|x\|^2-\frac{2a_j^\top x}{\tau}+\frac{\|a_j\|^2}{\tau^2}.\end{aligned}
\]
Consequently,
\[
\begin{aligned}\frac{b_j}{\tau}+\frac{\|a_j\|^2}{2\tau^2}-\frac12\|x-a_j/\tau\|^2&=\frac{b_j}{\tau}+\frac{\|a_j\|^2}{2\tau^2}-\frac{\|x\|^2}{2}+\frac{a_j^\top x}{\tau}-\frac{\|a_j\|^2}{2\tau^2}\\&=-\frac{\|x\|^2}{2}+\frac{a_j^\top x+b_j}{\tau}.\end{aligned}
\]
Define the common positive factor \(\chi(x):=(2\pi)^{-d/2}Z_*^{-1}\exp(-\|x\|^2/2)\). Substitution into the weighted Gaussian density gives
\[
\begin{aligned}\pi_j\varphi_{\xi,j}(x)&=\frac{\exp\!\left(b_j/\tau+\|a_j\|^2/(2\tau^2)-\frac12\|x-a_j/\tau\|^2\right)}{(2\pi)^{d/2}Z_*}\\&=\chi(x)\exp\!\left(\frac{a_j^\top x+b_j}{\tau}\right).\end{aligned}
\]
Since \(\chi(x)>0\), normalization yields
\[
\begin{aligned}p_{\xi,j}(x)&=\frac{\chi(x)\exp((a_j^\top x+b_j)/\tau)}{\chi(x)\sum_{k=1}^{n}\exp((a_k^\top x+b_k)/\tau)}\\&=\frac{\exp((a_j^\top x+b_j)/\tau)}{\sum_{k=1}^{n}\exp((a_k^\top x+b_k)/\tau)}=w_{\theta,j}^{(\tau)}(x).\end{aligned}
\]
The weight maps coincide, so their log-ratio partitions coincide. Therefore
\[
\mathcal C_{\delta,M}(\mathcal G_{n,d};D)\geq R_{\xi,\Lambda}=R_{\theta,\Lambda}\geq\left(\frac{K_{\mathrm G}}{\mathrm e r_{\mathrm G}}\right)^{r_{\mathrm G}}.
\]

Because \(1\leq r_{\mathrm G}\leq d\),
\[
(\mathrm e r_{\mathrm G})^{r_{\mathrm G}}\leq(\mathrm e d)^{r_{\mathrm G}}\leq(\mathrm e d)^d,
\]
and hence
\[
(\mathrm e d)^{-d}K_{\mathrm G}^{r_{\mathrm G}}\leq\mathcal C_{\delta,M}(\mathcal G_{n,d};D)\leq A_dK_{\mathrm G}^{r_{\mathrm G}}.
\]
Finally, \(M\geq0\) and \(n\geq2\) give
\[
M+1\leq2M+1\leq2(M+1),\qquad \frac{n^2}{4}\leq\frac{n(n-1)}2=\binom n2\leq\frac{n^2}{2},
\]
so
\[
\frac14(M+1)n^2\leq K_{\mathrm G}\leq(M+1)n^2.
\]
Since \(r_{\mathrm G}\leq d\),
\[
4^{-d}(M+1)^{r_{\mathrm G}}n^{2r_{\mathrm G}}\leq4^{-r_{\mathrm G}}(M+1)^{r_{\mathrm G}}n^{2r_{\mathrm G}}\leq K_{\mathrm G}^{r_{\mathrm G}}\leq(M+1)^{r_{\mathrm G}}n^{2r_{\mathrm G}}.
\]
Combining the estimates yields
\[
4^{-d}(\mathrm e d)^{-d}(M+1)^{r_{\mathrm G}}n^{2r_{\mathrm G}}\leq\mathcal C_{\delta,M}(\mathcal G_{n,d};D)\leq A_d(M+1)^{r_{\mathrm G}}n^{2r_{\mathrm G}},
\]
which proves both claimed asymptotic equivalences with constants depending only on \(d\).
\end{proof}

\begin{figure*}[h]
    \centering
    \includegraphics[width=\linewidth,height=0.80\textheight,keepaspectratio]{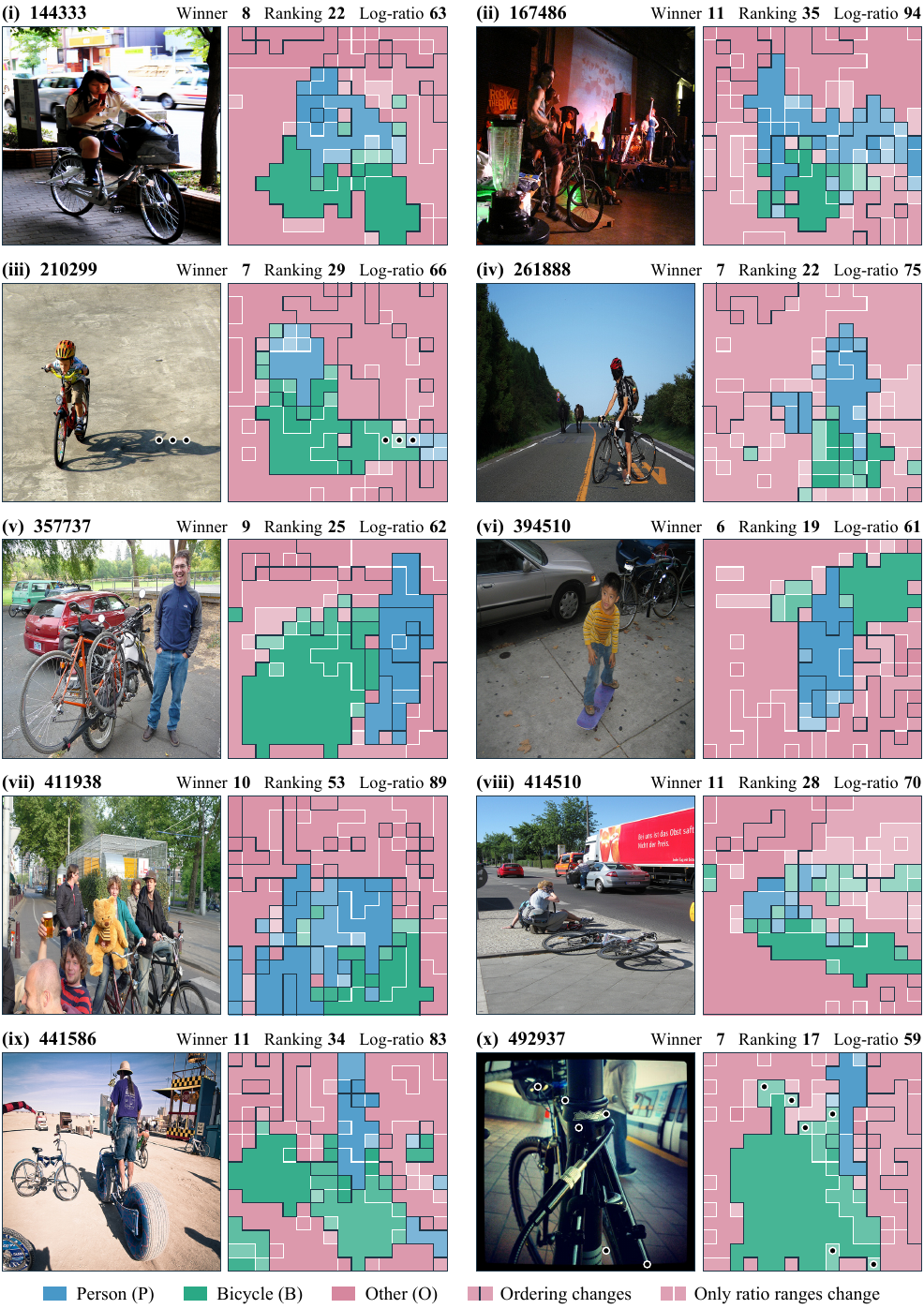}
    \caption{\textbf{Spatial variation in relative attention weights across ten additional COCO images.}
    Each case pairs the input image with its log-ratio partition on a \(16\times16\) patch grid. The header gives the COCO image ID and the connected region counts for the winning key, complete ordering, and log-ratio ranges. Hue identifies the winning key. Darker shades indicate a higher mean winning weight within a region. Dark lines mark changes in ordering. White lines mark changes in ratio ranges within a fixed ordering. Dots locate the patches discussed in cases~(iii) and~(x).}
    \label{fig:ten-cases}
    \Description{Ten photographs and their attention maps appear in five rows of two cases. In case (iii), three adjacent patches along a shadow cross a white boundary and then a dark boundary. In case (x), six separated patches share the same pairwise weight ranges within one connected ordering region.}
\end{figure*}

\section{Additional Experimental Results}
\label{app:spatial-experiments}

\subsection{Additional Images Experiments}
\label{app:image-experiments}

Fig.~\ref{fig:ten-cases} shows ten additional COCO images evaluated with the same attention head and comparison levels as in Section~\ref{sec:experimental-setup}. Across these images, the winning key, the complete weight ordering, and the pairwise log-ratio ranges yield \(87\), \(284\), and \(722\) connected regions, respectively. The white boundaries show where the log-ratio partition separates neighboring patches that share the same complete ordering. Cases~(i) and~(iv), for example, each have \(22\) ordering regions, yet their log-ratio partitions contain \(63\) and \(75\) regions. Of the \(137\) ordering regions that contain at least two patches across the ten images, \(94\) (\(68.6\%\)) split into multiple log-ratio regions.

\paragraph{A change in preference strength before a change in winner.}
Case~(iii) shows the reverse of the transition in Fig.~\ref{fig:four-cases}. Reading the three marked patches from left to right along the cyclist's shadow, the bicycle-to-person weight ratio \(w_B/w_P\) falls from \(16.34\) to \(1.39\) and then to \(0.85\). The first two patches share the ordering \(B>P>O\), although the bicycle key loses most of its lead. The person key takes the lead only at the third patch. For the same three patches, Fig.~\ref{fig:intro-weight-crossings}~(f) illustrates a reference level of \(s=0.75\) on the linearly interpolated bicycle share, corresponding to \(w_B/w_P=3\). Here we compare the measured ratios directly with \(2\), as specified in Section~\ref{sec:experimental-setup}. A decision rule requiring \(w_B>2w_P\) would therefore change its answer at the first boundary, one patch before a rule based on the winning key. The white and dark boundaries locate these two changes separately.

\begin{table*}[t]
    \centering
    \caption{Connected regions and changes in relative attention weights across all 34 evaluation images.}
    \label{tab:spatial-evaluation}
    \small
    \begin{tabular*}{\linewidth}{@{\extracolsep{\fill}}lrrr@{}}
        \toprule
        \multicolumn{4}{@{}l}{\textbf{(a) Connected regions under each comparison rule}}\\
        \midrule
        Statistic & Winning key & Complete ordering & Log-ratio ranges \\
        \midrule
        Total regions                 & 373 & \(1{,}080\) & \(2{,}831\) \\
        Mean per image                & 10.97 & 31.76 & 83.26 \\
        Range per image               & 5--32 & 16--65 & 53--123 \\
        Single-patch regions          & 146 (39.1\%) & 550 (50.9\%) & \(1{,}756\) (62.0\%) \\
        Regions with at least two patches & 227 & 530 & \(1{,}075\) \\
        \midrule
        \multicolumn{4}{@{}l}{\textbf{(b) Changes within the 530 ordering regions with at least two patches}}\\
        \midrule
        Change within a region & Regions & Share of 530 & Range per image \\
        \midrule
        Split by log-ratio comparisons & 364 & 68.7\% & 6--20 \\
        Top-two weight ratio crosses \(2\) & 214 & 40.4\% & 3--12 \\
        \bottomrule
    \end{tabular*}
    \Description{The three rules yield 373, 1080, and 2831 regions. Of the 530 ordering regions with multiple patches, 364 split under log-ratio comparisons. In 214 of these 530 regions, the largest weight exceeds twice the second largest at some patches and falls below that threshold at others.}
\end{table*}

\paragraph{The same ratio ranges recur in separate locations.}
In case~(x), one connected region of \(99\) patches has the ordering \(B>O>P\). Within it, only three combinations of pairwise ratio ranges occur, yet they form \(14\) connected log-ratio regions. The six dots mark one patch in each of six separate regions where \(1<w_B/w_O<2\) and \(w_O/w_P>2\). In each of these regions, the bicycle key receives less than twice the weight of the \emph{Other} key, and both receive more than twice the weight of the person key. Counting the combinations alone would merge these six locations and obscure where this pattern recurs.

\begin{figure*}[t]
    \centering
    \includegraphics[width=\linewidth,height=0.76\textheight,keepaspectratio]{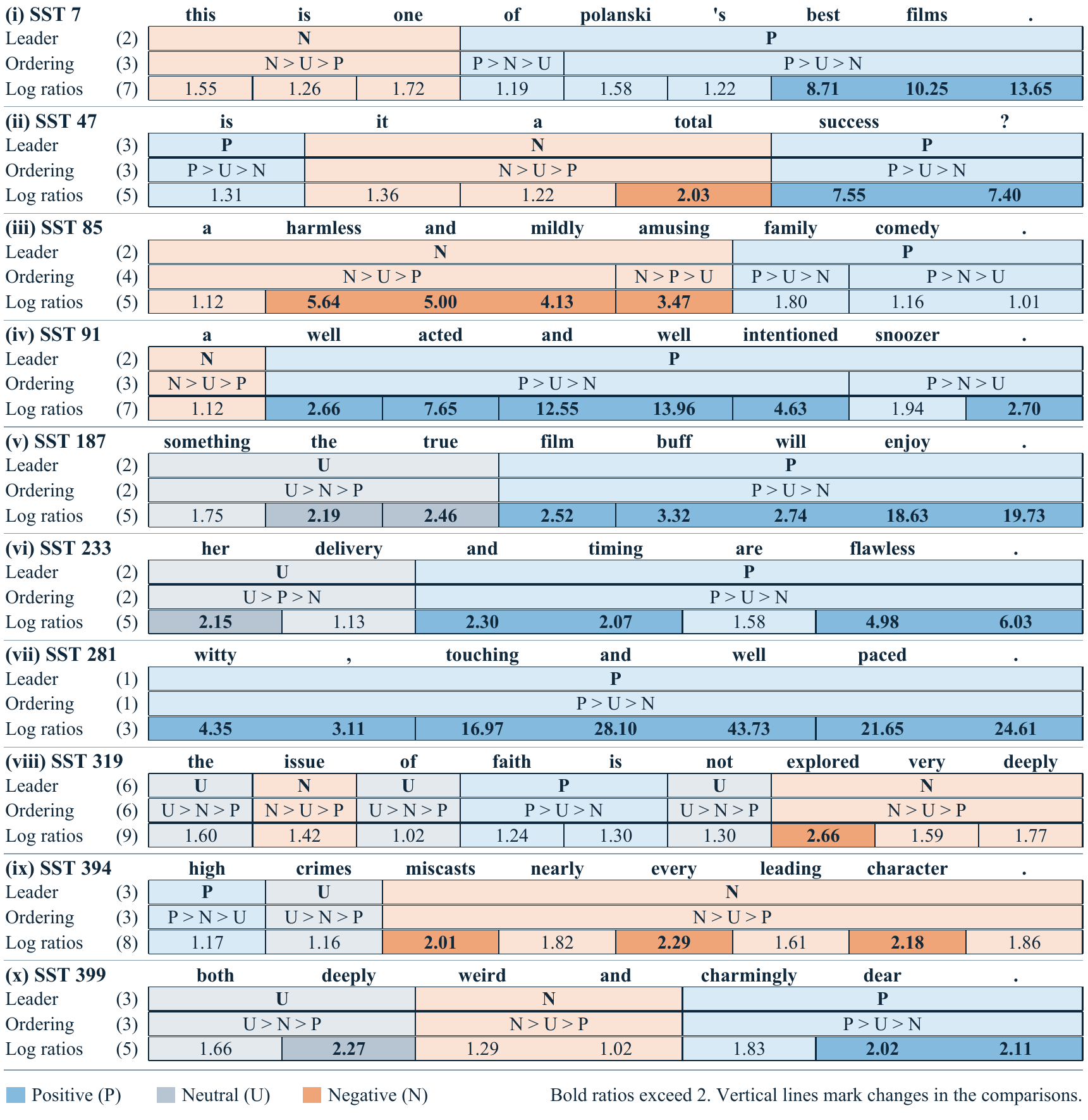}
    \caption{\textbf{Relative class probabilities across ten additional SST sentences.}
    Each token marks the end of a prefix. The three rows partition the prefixes by the leading class, complete ordering, and pairwise log-ratio ranges. Parentheses give the region counts. Blue, gray, and orange indicate positive (\(P\)), neutral (\(U\)), and negative (\(N\)) leads, respectively. The bottom row displays the ratio of the two largest probabilities on the original scale. Bold values exceed \(2\). Vertical lines in this row mark changes in the ratio range of any pair, including the two lower-ranked classes.}
    \label{fig:ten-text-cases}
\end{figure*}

\paragraph{Results on the full evaluation set.}
Table~\ref{tab:spatial-evaluation} summarizes the results for all \(8{,}704\) patches in the \(34\) evaluation images. In every image, the log-ratio partition yields more connected regions than the complete ordering. To see how often the additional boundaries reflect a change in the winner's lead, we examine ordering regions that contain at least two patches. The log-ratio comparisons split \(364\) of these \(530\) ordering regions (\(68.7\%\)). In \(214\) of the \(530\) regions (\(40.4\%\)), the largest weight exceeds twice the second largest at some patches and falls below that threshold at others. Every image contains between \(3\) and \(12\) such regions. Thus, a decision rule based on the size of the winner's lead can change its answer within a fixed ordering in every image we evaluated. The counts describe this head's weight allocation at the sampled grid resolution and do not establish a one-to-one correspondence with objects in the scene.

\subsection{Additional Text Experiments}
\label{app:text-experiments}

Fig.~\ref{fig:ten-text-cases} shows ten additional sentences from the Stanford Sentiment Treebank test set. We selected these short sentences to illustrate how individual tokens affect the comparisons in Section~\ref{sec:experimental-setup}. Across their \(77\) prefixes, the leading class, the complete ordering, and the pairwise log-ratio ranges yield \(26\), \(30\), and \(59\) connected regions, respectively. Of the \(19\) ordering regions containing at least two prefixes, \(16\) split into multiple log-ratio regions. In \(11\) of these \(16\) regions, the ratio of the two largest probabilities crosses \(2\).

\paragraph{A change in the decision within a fixed ordering.}
In case~(vi), the prefixes ending in \emph{timing}, \emph{are}, and \emph{flawless} all have the ordering \(P>U>N\). The ratio \(P/U\) falls from \(2.07\) to \(1.58\) and then rises to \(4.98\). The rule assigns a positive label at \emph{timing}, assigns no label at \emph{are}, and assigns a positive label again at \emph{flawless}. The leading class and the complete ordering remain unchanged across both transitions. The log-ratio partition locates each transition at the token where the comparison \(P>2U\) changes its outcome.

\paragraph{Changes between the two lower-ranked classes.}
In case~(vii), all seven prefixes share the ordering \(P>U>N\) and satisfy \(P>2U\). The rule therefore assigns a positive label throughout. The ratio \(U/N\), however, rises from \(1.34\) to \(3.69\) when \emph{touching} is added and falls from \(4.37\) to \(1.12\) when \emph{paced} is added. These two changes in the comparison \(U>2N\) divide a single ordering region into three log-ratio regions. They would matter to a rule comparing neutral and negative probabilities even though they leave the positive label unchanged.

\paragraph{The same ratio ranges recur at separate prefixes.}
In case~(ix), the six prefixes from \emph{miscasts} through the final period share the ordering \(N>U>P\). Both \(N\) and \(U\) exceed \(2P\) throughout. The ratio \(N/U\) alternates above and below \(2\), taking the values \(2.01\), \(1.82\), \(2.29\), \(1.61\), \(2.18\), and \(1.86\). Thus only two combinations of ratio ranges occur, yet they form six connected regions. As in the spatial example in Fig.~\ref{fig:ten-cases}~(x), counting distinct combinations alone would lose the locations at which a comparison outcome recurs.

\begin{table*}[t]
    \centering
    \caption{Connected regions and changes in relative class probabilities across all \(2{,}210\) test sentences. Each percentage in (b) uses the \(6{,}570\) ordering regions with at least two prefixes as its denominator. The final two rows divide the split regions according to whether the ratio of the two largest probabilities crosses \(2\). A sentence can contribute to both rows.}
    \label{tab:text-evaluation}
    \small
    \begin{tabular*}{\linewidth}{@{\extracolsep{\fill}}lrrr@{}}
        \toprule
        \multicolumn{4}{@{}l}{\textbf{(a) Connected regions under each comparison rule}}\\
        \midrule
        Statistic & Leading class & Complete ordering & Log-ratio ranges \\
        \midrule
        Total regions & \(8{,}010\) & \(11{,}994\) & \(20{,}817\) \\
        Mean per sentence & 3.62 & 5.43 & 9.42 \\
        Range per sentence & 1--15 & 1--19 & 1--27 \\
        Single-prefix regions & \(2{,}866\) (35.8\%) & \(5{,}424\) (45.2\%) & \(12{,}852\) (61.7\%) \\
        Regions with at least two prefixes & \(5{,}144\) & \(6{,}570\) & \(7{,}965\) \\
        \midrule
        \multicolumn{4}{@{}l}{\textbf{(b) Changes within the \(6{,}570\) ordering regions with at least two prefixes}}\\
        \midrule
        Change within a region & Regions & Share of \(6{,}570\) & Sentences affected \\
        \midrule
        Split by log-ratio comparisons & \(3{,}952\) & 60.2\% & \(2{,}044\) \\
        \quad Split with a change in decision & \(2{,}417\) & 36.8\% & \(1{,}625\) \\
        \quad Split with the same decision & \(1{,}535\) & 23.4\% & \(1{,}118\) \\
        \bottomrule
    \end{tabular*}
\end{table*}

\paragraph{Results on the full test set.}
Table~\ref{tab:text-evaluation} summarizes all \(42{,}405\) prefixes. The log-ratio partition yields more regions than the complete ordering in \(2{,}044\) of the \(2{,}210\) sentences. In \(1{,}625\) sentences, at least one pair of consecutive prefixes has the same ordering but differs in whether the rule assigns a label. In \(1{,}118\) sentences, at least one ordering region splits while the decision stays fixed. Across the full test set, \(1{,}556\) ordering regions contain a combination of ratio ranges that recurs after an interruption. These results confirm that even when the class ordering remains fixed, our log-ratio partition reveals which changes in relative probabilities affect label assignment and where the same comparison outcomes recur.

\end{document}